%% file: main.tex
\documentclass[pdflatex,sn-nature,iicol]{sn-jnl}

\usepackage{graphicx}%
\usepackage{etoolbox}
\usepackage{multirow}%
\usepackage{amsmath,amssymb,amsfonts}%
\usepackage{amsthm}%
\usepackage{mathrsfs}%
\usepackage[title]{appendix}%
\usepackage{xcolor}%
\usepackage{textcomp}%
\usepackage{manyfoot}%
\usepackage{booktabs}%
\usepackage{algorithm}%
\usepackage{algorithmicx}%
\usepackage{algpseudocode}%
\usepackage{listings}%
\usepackage{pifont}
\usepackage{makecell}
\usepackage{tabularx}
\usepackage{colortbl}
\usepackage{placeins}
\usepackage[most]{tcolorbox}
\usepackage[T1,OT1]{fontenc}

\definecolor{darkgreen}{RGB}{0,120,0}
\definecolor{good}{RGB}{200,255,200}
\definecolor{bad}{RGB}{255,200,200}
\definecolor{neutral}{RGB}{255,255,200}

\definecolor{promptink}{HTML}{22272A}
\definecolor{prompthead}{HTML}{EFF1F2}
\definecolor{promptborder}{HTML}{AFB4B8}
\definecolor{promptnormal}{HTML}{306B50}
\definecolor{promptabnormal}{HTML}{A33D35}
\definecolor{promptochrehead}{HTML}{F6EBDD}
\definecolor{promptochreink}{HTML}{62421E}
\definecolor{promptochreborder}{HTML}{BDB4A7}
\definecolor{promptochreaccent}{HTML}{B77930}
\definecolor{promptneutralaccent}{HTML}{626B70}
\newtcolorbox{promptbox}[2][]{%
  enhanced,breakable,colback=white,colbacktitle=prompthead,
  colframe=promptborder,coltitle=promptink,colupper=promptink,
  boxrule=0.5bp,titlerule=0.35bp,arc=2bp,outer arc=2bp,
  title={\strut#2},fonttitle=\fontencoding{T1}\fontfamily{phv}\fontsize{8.4bp}{10.2bp}\selectfont\bfseries,
  fontupper=\fontencoding{T1}\fontfamily{phv}\fontsize{8bp}{10bp}\selectfont\raggedright,
  before upper={\colorlet{nrm}{promptnormal}\colorlet{abn}{promptabnormal}},
  boxsep=0pt,left=6.7bp,right=6.7bp,top=5bp,bottom=5bp,
  toptitle=4.5bp,bottomtitle=4.5bp,#1}
\tcbset{prompt ochre/.style={%
  colbacktitle=promptochrehead,coltitle=promptochreink,colframe=promptochreborder,
  overlay={\begin{tcbclipframe}
    \fill[promptochreaccent] (frame.north west) rectangle ([yshift=-1.6bp]frame.north east);
  \end{tcbclipframe}}},
  prompt neutral/.style={%
  top=4bp,bottom=4bp,
  before upper={\colorlet{nrm}{promptink}\colorlet{abn}{promptink}},
  overlay={\begin{tcbclipframe}
    \fill[promptneutralaccent] (frame.north west) rectangle ([yshift=-1.6bp]frame.north east);
  \end{tcbclipframe}}}}

\definecolor{exampleink}{HTML}{252B2E}
\definecolor{examplemuted}{HTML}{626B70}
\definecolor{exampleborder}{HTML}{AFB7BB}
\definecolor{examplehead}{HTML}{F2F4F5}
\definecolor{exampleochreink}{HTML}{735025}
\definecolor{examplescoreback}{HTML}{EDEEEF}
\definecolor{examplenormalback}{HTML}{EAF3EE}
\definecolor{exampleabnormalback}{HTML}{F8ECE9}
\newcommand{\tagstrut}{\vphantom{\tagabnormal{abnormal}}}
\colorlet{abn}{red!70!black}
\colorlet{nrm}{darkgreen!85!black}
\definecolor{ochre}{HTML}{CC7722}
\definecolor{ochredark}{HTML}{A0581A}
\definecolor{ochrelight}{HTML}{F5E4D3}
\newcommand{\qtag}[3]{{\setlength{\fboxsep}{1.45pt}\raisebox{0.15ex}{\colorbox{#2}{\fontencoding{T1}\fontfamily{phv}\fontsize{6.5bp}{7.5bp}\selectfont\bfseries\color{#1}#3}}}}
\newcommand{\tagnormal}[1]{\qtag{promptnormal}{examplenormalback}{#1}}
\newcommand{\tagabnormal}[1]{\qtag{promptabnormal}{exampleabnormalback}{#1}}
\newcommand{\tagpref}[1]{{\setlength{\fboxsep}{1.4bp}\setlength{\fboxrule}{0.35bp}\raisebox{0.15ex}{\fcolorbox{exampleborder}{examplehead}{\fontencoding{T1}\fontfamily{phv}\fontsize{6.5bp}{7.5bp}\selectfont\color{examplemuted}#1}}}}
\usetikzlibrary{positioning,calc,arrows.meta}
\newcommand{\spn}[1]{{\setlength{\fboxsep}{1.5pt}\colorbox{examplenormalback}{\textcolor{promptnormal}{#1}}}}
\newcommand{\spa}[1]{{\setlength{\fboxsep}{1.5pt}\colorbox{exampleabnormalback}{\textcolor{promptabnormal}{#1}}}}

\newcommand{\grey}[1]{\textcolor{black!50}{#1}}
\newcommand{\ci}[3]{#1\,{\tiny[#2,\,#3]}}
\newcommand{\pmsd}[2]{$#1{\scriptstyle\pm#2}$}
\input{tables/numbers}


\newtcolorbox{qpanel}[2][]{%
  enhanced,colback=white,colframe=exampleborder,colupper=exampleink,
  boxrule=0.45bp,arc=2bp,outer arc=2bp,boxsep=0pt,
  left=7bp,right=7bp,top=5bp,bottom=5bp,width=\linewidth,
  title={\strut#2},coltitle=exampleink,colbacktitle=examplehead,
  fonttitle=\fontencoding{T1}\fontfamily{phv}\fontsize{7.6bp}{9.4bp}\selectfont\bfseries,
  fontupper=\fontencoding{T1}\fontfamily{phv}\fontsize{6.9bp}{9.6bp}\selectfont,
  titlerule=0pt,toptitle=2.5bp,bottomtitle=2.5bp,#1}
\tcbset{example ochre/.style={%
  colbacktitle=promptochrehead,coltitle=exampleochreink,arc=0bp,outer arc=0bp}}

\begin{document}

\title[OCHRE]{Calibrating the weight of normal and abnormal findings in radiology report evaluation}

\author*[1]{\fnm{Lukas} \sur{Buess}}\email{lukas.buess@fau.de}
\author[1]{\fnm{Tri-Thien} \sur{Nguyen}}
\author[2]{\fnm{Hannah Marie} \sur{Schuster}}
\author[1,3]{\fnm{Paula Andrea} \sur{Perez-Toro}}
\author[1]{\fnm{Tomas} \sur{Arias-Vergara}}
\author[1]{\fnm{Andreas} \sur{Maier}}

\affil[1]{\orgdiv{Pattern Recognition Lab}, \orgname{Friedrich-Alexander-Universit\"at Erlangen-N\"urnberg}, \orgaddress{\street{Martensstr. 3}, \city{Erlangen}, \postcode{91058}, \country{Germany}}}
\affil[2]{\orgdiv{Department of Diagnostic and Interventional Radiology}, \orgname{University Hospital Augsburg}, \orgaddress{\street{Stenglinstr. 2}, \city{Augsburg}, \postcode{86156}, \country{Germany}}}
\affil[3]{\orgdiv{Chair for AI in Healthcare and Medicine}, \orgname{Technical University of Munich}, \orgaddress{\street{Ismaninger Str. 22}, \city{Munich}, \postcode{81675}, \country{Germany}}}

\abstract{Automated metrics often weight normal and abnormal findings equally when evaluating generated radiology reports, although omitted or hallucinated abnormalities matter more clinically. Building on the GREEN metric, we introduce OCHRE, which compares generated and reference reports, explains finding-level matches and errors, and scores them using radiologist-calibrated weights that distinguish normal from abnormal findings. The abnormal-finding counts also yield dataset-level precision, recall and F1, providing familiar classification measures. Upweighting abnormal relative to normal findings and excluding errors in normal findings improved agreement with radiologists; adjusting error-type weights gave no further gain. We fine-tuned 18 open-weight models (six families, 270M--8B parameters) and release RadEval-MF, adding 324 radiologist-annotated, text-grounded matched findings to the error-annotated RadEval dataset. OCHRE exceeded GREEN on three radiologist benchmarks (accuracy 0.70 against 0.62; correlations 0.65 against 0.59, 0.49 against 0.39), including one with mainly non-chest reports. Both the new evaluator and revised scoring improved agreement with radiologists.}


\makeatletter
\patchcmd{\@maketitle}{Corresponding author(s). E-mail(s):}{Corresponding author. E-mail:}{}{\PackageError{OCHRE}{Corresponding-author wording patch failed}{}}
\renewcommand{\corrauthemail}{\setcounter{footnote}{0}\textcolor{blue}{lukas.buess@fau.de}}
\makeatother
\maketitle

\section{Introduction}\label{sec:intro}

\begin{figure*}[!tp]
\centering
\includegraphics[width=\textwidth]{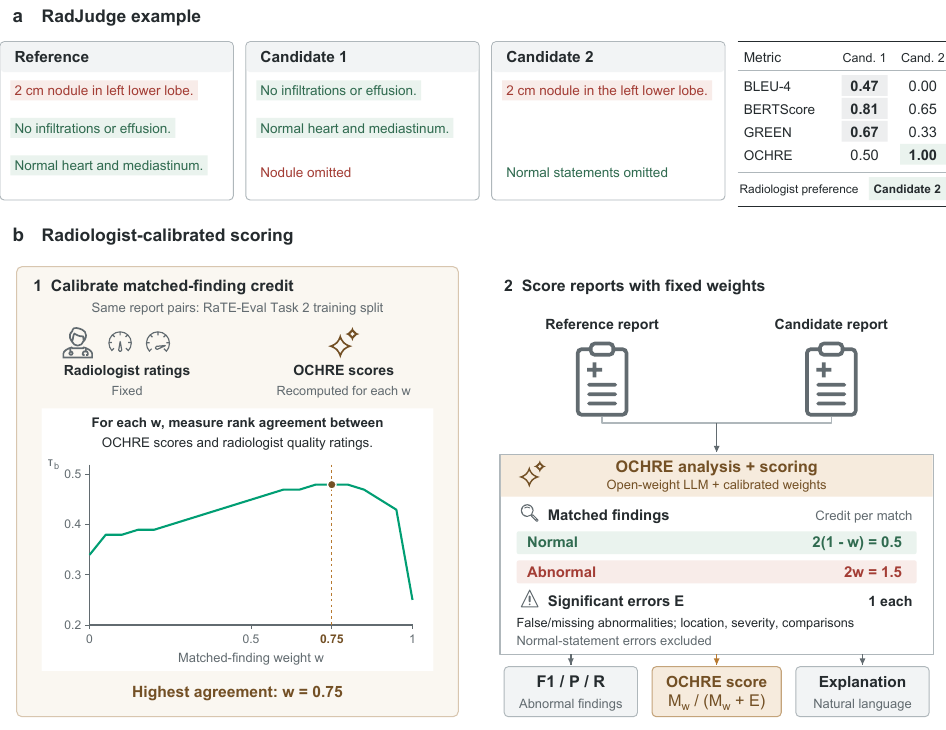}
\caption{Motivation and overview. (a) RadJudge example~\cite{baharoon2026crimson}: Candidate~1 omits the nodule (red), whereas Candidate~2 omits the normal findings (green). BLEU-4, BERTScore and GREEN favour Candidate~1; OCHRE ($w=0.75$) agrees with the radiologists’ preference for Candidate~2. Supplementary Fig.~\ref{fig:qualitative} shows the finding-level analyses. (b) OCHRE labels matched findings and significant false or missing findings as normal or abnormal and explains each. The calibration curve shows Kendall's $\tau_b$ between OCHRE scores and radiologist quality ratings on the RaTE-Eval Task~2 training split, with the selected $w=0.75$ marked. The score is $M_w/(M_w+E)$ (equation~\eqref{eq:green2}), where $M_w$ weights abnormal and normal matches by $2w$ and $2(1-w)$, respectively, and $E$ counts significant errors excluding normal-statement errors. OCHRE-P, -R and -F1 summarise abnormal findings across a dataset as precision, recall and F1.}
\label{fig:overview}
\end{figure*}

Radiology report generation models are evaluated by comparing generated text with radiologist-authored reference reports. Systems now range from chest radiograph assistants to generalist medical models and long, multi-organ computed tomography and magnetic resonance reporting~\cite{buess2025large,zhang2024generalist,zhou2026medversa,sellergren2025medgemma,chen2024chexagent,pellegrini2025radialog,bannur2024maira,tanida2023interactive,buess2026alo,blankemeier2026merlin,hamamci2026generalist,mrrate2026}. Automated metrics rank these systems on leaderboards and benchmarks such as ReXrank~\cite{zhang2024rexrank} and VLM3D~\cite{hamamci2026generalist}, and increasingly serve as training rewards~\cite{delbrouck-etal-2022-improving,zhang-etal-2025-editgrpo,wang2025mrg,myronenko2026nv}; what a metric measures therefore shapes both how systems are ranked and how they are trained.

Measures from general natural language processing (NLP), such as the lexical BLEU and ROUGE and the embedding-based BERTScore, can score a report that omits an abnormality as highly as one that reports it~\cite{papineni-etal-2002-bleu,lin2004rouge,zhang2019bertscore,ostmeier2024green}. Clinically oriented metrics compare labels, entities or radiology-specific representations~\cite{smit-etal-2020-combining,yu2023evaluating,zhao-etal-2024-ratescore,hamamci2025crg,xu-etal-2025-radeval}, some of them restricted to predefined label sets~\cite{smit-etal-2020-combining,hamamci2025crg}. More recent metrics use large language models (LLMs) to extract and compare findings in free text or to judge reports directly, without a fixed label set~\cite{huang2024fineradscore,aali2026toward,zhang2026gema,bologna2026vert}. Most metrics, including LLM-based ones, share two limitations: a single score that does not show which findings were right or wrong, and equal or fixed weighting of findings, although omitted or hallucinated abnormalities carry a different clinical risk from discrepancies in normal statements~\cite{zhang2025automated,roschewitz2026radagent}.

GREEN addresses the first limitation~\cite{ostmeier2024green}: an LLM identifies shared findings, counts clinically significant errors in six categories and explains each item; the score divides matched findings by matched findings plus errors. Equal weighting can let normal findings outweigh missed abnormalities. In the RadJudge example (Fig.~\ref{fig:overview}a), nine of twelve comparison metrics failed to reproduce the radiologists' preference for a report containing a nodule over one containing only normal findings: eight preferred the latter and one tied them. CRIMSON instead excludes normal findings because their reporting varies with radiologist style~\cite{baharoon2026crimson}. Neither study tested how weighting normal findings affects agreement with radiologists.

CRIMSON also grades errors by clinician-defined severity, which improved agreement with radiologist annotations, and adds attribute-level errors and patient context~\cite{baharoon2026crimson}. Its prompt and severity rubric primarily target chest radiographs.

Other evaluators trade explanation or openness for speed. Encoder-based regressors such as CREPE predict error counts fast enough to serve as training rewards but give no explanation~\cite{cho-etal-2025-crepe}. Many LLM-based evaluators rely on closed-source models by default, such as GPT-5.2 for CRIMSON~\cite{baharoon2026crimson} and Claude Opus 4.8 for RadMatch~\cite{corbiere2026radmatch}. This creates barriers to clinical use: sensitive reports may need to remain within the institution, and closed models can change, become unavailable or produce different outputs for identical inputs, making scores difficult to reproduce~\cite{baharoon2026crimson,corbiere2026radmatch}. CRIMSON's distilled MedGemma 4B runs locally, but its training annotations are not public~\cite{baharoon2026crimson}.

Here we present OCHRE (\textbf{O}pen-weight, \textbf{C}alibrated, \textbf{H}uman-aligned \textbf{R}eport \textbf{E}valuation), which distinguishes normal from abnormal findings and calibrates their contribution to report evaluation against radiologist judgements. We build on GREEN's finding-level framework to isolate scoring effects on fixed evaluator outputs. GREEN is openly released and widely used~\cite{zhang2024rexrank,ostmeier2024green}; changing error categories, prompt and score together would obscure their contributions. OCHRE keeps GREEN's error categories, output format, training pairs and GPT-4 analyses, adding a normal or abnormal label to each matched finding and significant false or missing finding (Fig.~\ref{fig:overview}b). Applying GREEN's scoring formula to OCHRE's outputs gives normal and abnormal matches equal credit and counts all errors labelled clinically significant. OCHRE instead gives abnormal matches more credit and excludes errors involving normal findings from the clinically significant error count. Abnormal-only credit removes normal findings, as in CRIMSON. These choices and intermediate weights can therefore be compared on the same outputs. We calibrated matched-finding and error weights against radiologist ratings.

Aggregating OCHRE's abnormal-finding counts across a dataset yields precision, recall and F1, providing familiar summaries of false and missed abnormal findings. Its prompt and output also support other imaging modalities, as tested on RaTE-Eval~\cite{zhao-etal-2024-ratescore}. We fine-tuned 18 open-weight models from six model families (270M--8B parameters) on GREEN's corpus, after using an open-weight model to label individual findings as normal or abnormal. No proprietary model is therefore needed to reproduce the training targets or run the evaluator. We evaluated OCHRE on six radiologist-annotated benchmarks from five studies, covering preferences, quality ratings and error counts. Most cover chest radiography; RaTE-Eval includes computed tomography, magnetic resonance imaging and ultrasound.

Matched findings reward correct content, so they also need to be validated. Existing radiologist-annotated benchmarks mainly provide error counts, quality ratings or preferences~\cite{yu2023radiology,xu-etal-2025-radeval,zhao-etal-2024-ratescore,ostmeier2024green,baharoon2026crimson}. However, none marks the shared normal and abnormal findings as text spans in both reports. We therefore introduce RadEval-MF, which extends the error-annotated RadEval dataset with 324 radiologist-annotated matches across 208 report pairs. Each match links text spans in the candidate and reference reports and is labelled normal or abnormal. These annotations let us assess whether the evaluator finds the right matches and, separately, whether it labels them correctly. We release RadEval-MF with this work.

In our experiments, agreement with radiologist ratings was highest when abnormal findings counted three times as much as normal ones and errors in normal findings were excluded from scoring; adjusting error-type weights gave no further gain. OCHRE agreed more closely with radiologists than GREEN on all three preference and rating benchmarks, including one predominantly covering non-chest reports. Its error counts agreed with radiologists similarly to GREEN's on ReXVal and RaTE-Eval Task~1 and more closely on RadEval. On RadEval-MF, OCHRE and GREEN both achieved a matched-finding identification F1 of 0.67. OCHRE's normal/abnormal classification macro-F1 was 0.97 for aligned findings.

\begin{figure*}[!tp]
\centering
\includegraphics[width=0.95\linewidth]{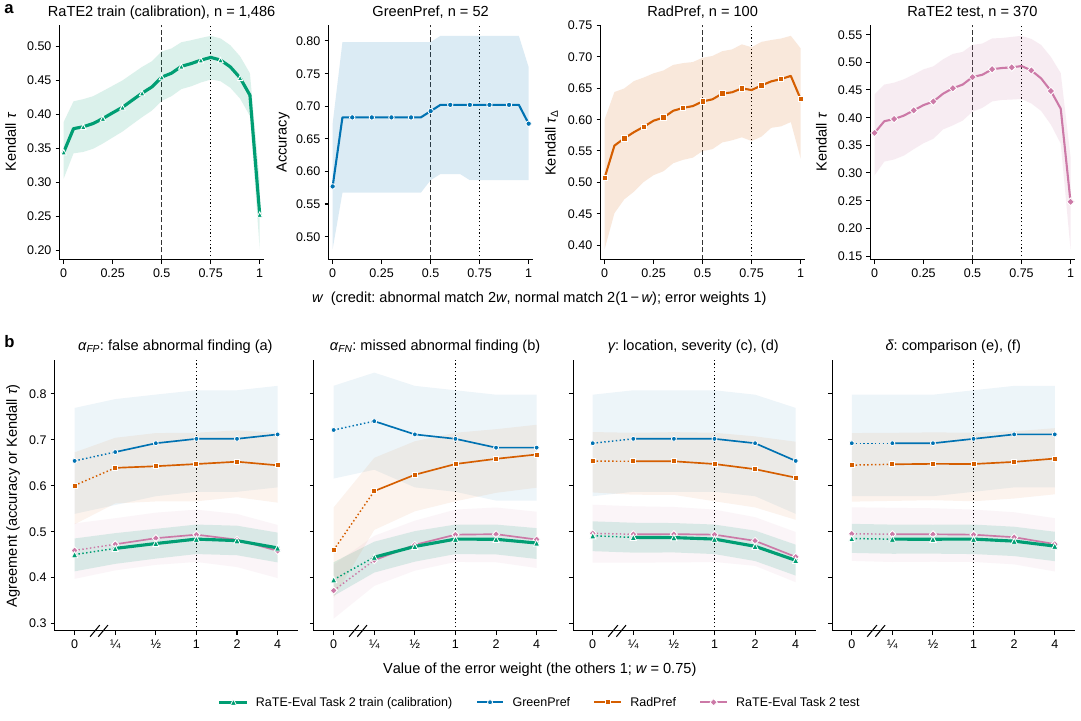}
\caption{Calibration of the OCHRE weights (Qwen-3 8B evaluator). Weights were calibrated only on the RaTE-Eval Task~2 training split (green); GreenPref, RadPref and the RaTE-Eval Task~2 test split are shown for comparison. (a) Agreement for different weights $w$ of matched findings (abnormal $2w$, normal $2(1-w)$). (b) Agreement when one error weight was changed at a time at $w=0.75$: false ($\alpha_{\mathrm{FP}}$) and missing ($\alpha_{\mathrm{FN}}$) abnormal findings, location and severity errors ($\gamma$) and comparison errors ($\delta$). Dashed vertical lines, equal weights for normal and abnormal findings ($w=0.5$); dotted, calibrated values.}\label{fig:weight}
\end{figure*}

\section{Results}\label{sec:results}

Like GREEN, OCHRE counts matched findings and clinically significant errors between a reference and a candidate report, but it also labels each finding as normal or abnormal (Fig.~\ref{fig:overview}). To test whether this distinction brings automated evaluation closer to radiologists, we proceeded in three steps. First, we calibrated the weights of matched findings and error types using radiologist quality ratings from the training split of RaTE-Eval Task~2. Second, we compared OCHRE with GREEN, CRIMSON (its released MedGemma 4B model), general NLP metrics and clinically specialised metrics on seven radiologist-annotated benchmarks covering preferences and quality ratings, error counts and scores, and matched findings. Whereas new metrics are often validated mainly on data from a single group, these benchmarks were created by different research groups from reports of several institutions, which allowed us to assess generalisability beyond a single dataset and, with RaTE-Eval, beyond chest radiographs. Third, to see which model size is needed, we compared 18 fine-tuned models of 270M to 8B parameters on how closely they reproduced the target annotations, and report computing costs. Unless stated otherwise, OCHRE refers to our Qwen-3 8B evaluator; the smaller Qwen-3 4B and 1.7B evaluators are shown in grey as a size ablation in the benchmark tables.

\subsection{Calibrating the scoring weights}\label{sec:results_weight}
We calibrated the weights exclusively on the official training split of RaTE-Eval Task~2 (\nTrainPairs{} pairs), using Kendall's $\tau$ between OCHRE scores and radiologist quality ratings. Results on GreenPref, RadPref and the RaTE-Eval Task~2 test split illustrate how agreement changed with the weights across different data sources (Fig.~\ref{fig:weight}); these sets were not used to select or adjust weights.

Following GREEN's scoring structure, the OCHRE score divides the weighted matched findings by the sum of weighted matched findings and weighted clinically significant errors (equation~\eqref{eq:green2}, Methods). The parameter $w$ controls the credit for matched findings, while separate weights control the error penalties. The first experiment varied $w$ (Fig.~\ref{fig:weight}a): abnormal matches receive $2w$ and normal matches $2(1-w)$, so that the two weights average to one, as GREEN's unit weights do; $w=0.5$ gives equal credit, as in GREEN, and $w=1$ credits abnormal findings only. Agreement on the training split rose from \tauTrainEqual{} with equal credit to \tauTrainWstar{} at $w=\wStar$, which gives abnormal findings three times the credit of normal findings. Agreement remained similar for $w$ between 0.6 and 0.8 (Supplementary Table~\ref{tab:weights}). Agreement declined steadily towards $w=0$, where matched abnormal findings receive no credit. Normal findings nevertheless contributed: agreement fell for $w$ above 0.8 (0.45 at $w=0.9$) and dropped sharply at $w=1$ (0.25). The RaTE-Eval Task~2 test split followed a similar pattern: $\tau$ rose from 0.47 at $w=0.5$ to 0.49 at $w=0.75$ and fell to 0.25 at $w=1$.

RadPref showed a similar trend: agreement rose from 0.63 at equal credit to 0.67 at $w=0.95$, then fell to 0.63 at $w=1$. On GreenPref the trend was less pronounced: accuracy changed little between $w=0.05$ and 0.95 (0.68--0.70) but also fell at $w=1$ (0.67).

The second experiment varied one error weight at a time from 0 to 4 at $w=\wStar$ (Fig.~\ref{fig:weight}b). Training agreement changed little when error weights were adjusted, so GREEN's unit weights were retained. Removing the penalty for missing abnormal findings reduced agreement most on the training split (\tauTrainFNzero{} against \tauTrainWstar{}), the RaTE-Eval Task~2 test split (\tauTestFNzero{} against 0.49) and RadPref (0.46 against 0.65). GreenPref accuracy instead rose from 0.70 to 0.72. Increasing this penalty raised RadPref agreement but lowered GreenPref accuracy. On the training split, removing the penalty for false abnormal findings lowered agreement to \tauTrainFPzero{}, while weighting location and severity errors four times as heavily lowered it to \tauTrainAttrFour{}; comparison errors had little effect.

\begin{tableorg}[!t]
\centering
\tablebodyfont
\setlength{\tabcolsep}{3pt}
\renewcommand{\arraystretch}{1.12}
\caption{Agreement with radiologist preferences and ratings. GreenPref, pairwise accuracy with half credit for ties (52 pairs); RadPref, Kendall's $\tau_\Delta$ (100 pairs); RaTE2, Kendall's $\tau$ on the RaTE-Eval Task~2 test split (370 pairs). Brackets, 95\% bootstrap confidence intervals. Mean rank uses unrounded scores and equal benchmark weights. \textbf{Bold}/\underline{underlined}: best/second displayed values. Grey: unranked OCHRE ablations. GREEN scoring: equal match credit, all clinically significant errors included.}\label{tab:pref}
\resizebox{\columnwidth}{!}{%
\begin{tabular}{@{}lcccc@{}}
\toprule
Metric & \makecell{GreenPref\\acc $\uparrow$} & \makecell{RadPref\\$\tau_\Delta$ $\uparrow$} & \makecell{RaTE2\\$\tau$ $\uparrow$} & \makecell{Mean\\rank $\downarrow$} \\
\midrule
\input{tables/table2_preferences.tex} 
\botrule
\end{tabular}%
}
\end{tableorg}

\begin{tableorg}[!t]
\centering
\tablebodyfont
\setlength{\tabcolsep}{3pt}
\renewcommand{\arraystretch}{1.12}
\caption{Error-count agreement on ReXVal (200 pairs; counts averaged over six radiologists) and RadEval (624 pairs). Mean absolute error $\pm$ s.d. for clinically significant error totals and exact-count accuracy for categories (a)--(f) after rounding. OCHRE's counts exclude errors in normal statements. Grey rows: unranked OCHRE ablations.}\label{tab:mae}
\resizebox{\columnwidth}{!}{%
\begin{tabular}{@{}lccccccc@{}}
\toprule
 & Sig.\ total & \multicolumn{6}{c}{Accuracy $\uparrow$} \\
\cmidrule{3-8}
Metric & MAE $\downarrow$ & (a) & (b) & (c) & (d) & (e) & (f) \\
\midrule
\input{tables/table3_error_counts.tex} 
\botrule
\end{tabular}%
}
\end{tableorg}

\begin{table*}[!t]
\centering
\tablebodyfont
\setlength{\tabcolsep}{3pt}
\renewcommand{\arraystretch}{1.12}
\caption{Kendall's $\tau$ with radiologist annotations. Left: clinically significant error counts (ReXVal, RadEval) and the normalised error score of RaTE-Eval Task~1 (RaTE1). Right: matched-finding counts on RadEval-MF. Higher values indicate agreement; brackets, 95\% bootstrap confidence intervals. EC, the evaluator's own error count; MF, its own matched-finding count (CRIMSON, abnormal only); CREPE counts significant and insignificant errors; --, not applicable. \textbf{Bold}/\underline{underlined}: best/second displayed values. Grey rows: unranked OCHRE ablations.}\label{tab:tau}
\resizebox{\textwidth}{!}{%
\begin{tabular}{@{}lcccccc@{}}
\toprule
 & \multicolumn{3}{c}{Error annotations} & \multicolumn{3}{c}{Matched findings (RadEval-MF)} \\
\cmidrule(lr){2-4}\cmidrule(lr){5-7}
Metric & ReXVal $\uparrow$ & RadEval $\uparrow$ & RaTE1 $\uparrow$ & total $\uparrow$ & normal $\uparrow$ & abnormal $\uparrow$ \\
\midrule
\input{tables/table4_kendall_tau.tex} 
\botrule
\end{tabular}%
}
\end{table*}

The calibrated weights thus differ from GREEN's only in the credit for matched findings (1.5 for abnormal and 0.5 for normal findings) and in not penalising errors in normal statements (equation~\eqref{eq:final}). Their effect is illustrated by a radiologist-labelled RadJudge case~\cite{baharoon2026crimson} (Fig.~\ref{fig:overview}a; Supplementary Fig.~\ref{fig:qualitative}). OCHRE with GREEN's scoring formula favours two normal statements over the nodule alone. Calibration reverses this ranking, matching the radiologists' preference.

\subsection{Radiologist preferences}\label{sec:results_preferences}

We evaluated radiologist preferences (GreenPref, RadPref) and quality ratings (RaTE-Eval Task~2 test split). OCHRE had the lowest mean rank across the three benchmarks (1.3; RadCliQ-v1 second, 4.0; Table~\ref{tab:pref}). It led GreenPref (0.70 against ROUGE's 0.69), matched RadCliQ-v1 at displayed precision on RaTE-Eval Task~2 ($\tau=0.49$), and placed second on RadPref behind CRIMSON ($\tau_\Delta=0.66$). OCHRE exceeded GREEN on GreenPref (accuracy 0.70 [0.59, 0.81] against 0.62 [0.50, 0.74]), RadPref ($\tau_\Delta=0.65$ [0.57, 0.72] against 0.59 [0.51, 0.67]) and RaTE-Eval Task~2 ($\tau=0.49$ [0.43, 0.55] against 0.39 [0.32, 0.47]). OCHRE with GREEN's scoring formula reached 0.66, 0.61 and 0.49, respectively; revised scoring improved GreenPref and RadPref but left RaTE-Eval unchanged.

By modality, OCHRE's correlations exceeded GREEN's on CT (0.51 against 0.32) and MRI (0.52 against 0.35), but were lower on ultrasound (0.41 against 0.43) and X-ray (0.50 against 0.61; Supplementary Table~\ref{tab:task2_modality}). OCHRE also exceeded CRIMSON's released MedGemma 4B ($\tau=0.25$ [0.18, 0.32]), whose severity rubric targets chest radiographs.

\begin{table*}[!t]
\centering
\tablebodyfont
\setlength{\tabcolsep}{3pt}
\renewcommand{\arraystretch}{1.12}
\caption{Agreement with radiologist matched findings on RadEval-MF (208 pairs, 324 findings). Counts: mean absolute error (MAE, mean $\pm$ s.d.) of the number of matched findings per pair and exact-count accuracy (Acc.), the share of pairs with the correct number. Finding level, after automatic alignment with the radiologists' spans: identification F1 ignores the normal/abnormal label, classification macro-F1 scores only the label, end-to-end F1 requires both. Brackets, 95\% bootstrap confidence intervals; NA, not available. Grey rows: unranked OCHRE ablations.}\label{tab:matched_finding_evaluation}
\begin{tabular}{@{}lccccccccc@{}}
\toprule
 & \multicolumn{2}{c}{Total findings} & \multicolumn{2}{c}{Normal findings} & \multicolumn{2}{c}{Abnormal findings} & \multicolumn{3}{c}{Finding-level evaluation} \\
\cmidrule(lr){2-3}\cmidrule(lr){4-5}\cmidrule(lr){6-7}\cmidrule(lr){8-10}
Model & MAE $\downarrow$ & Acc.\ $\uparrow$ & MAE $\downarrow$ & Acc.\ $\uparrow$ & MAE $\downarrow$ & Acc.\ $\uparrow$ & \makecell{Identification\\F1 $\uparrow$} & \makecell{Class.\\macro-F1 $\uparrow$} & \makecell{End-to-end\\F1 $\uparrow$} \\
\midrule
\input{tables/table5_radevalmf_agreement.tex} 
\botrule
\end{tabular}
\end{table*}

\subsection{Radiologist error annotations}\label{sec:results_errors}

We tested whether the evaluators count clinically significant errors as radiologists do, using error counts (ReXVal, RadEval) and a normalised error score (RaTE-Eval Task~1). We compared absolute counts only with GREEN, because OCHRE builds on its training corpus and error categories. OCHRE, whose reported error count excludes errors in normal statements, had a similar mean absolute error (MAE) to GREEN on ReXVal (0.88 against 0.84) and a lower MAE on RadEval (1.56 against 1.96; Table~\ref{tab:mae}). On RadEval, exact-count accuracy was also higher for false and missing findings (0.60 against 0.37 and 0.44 against 0.38, respectively). Including normal-statement errors increased MAE to 0.98 on ReXVal and 2.10 on RadEval and reduced $\tau$ from 0.73 to 0.72 and from 0.54 to 0.43, respectively, supporting their exclusion on these benchmarks.

OCHRE's error count (EC row) correlated with the annotations at $\tau=0.73$ on ReXVal, 0.54 on RadEval and 0.25 on RaTE-Eval Task~1, against 0.74, 0.44 and 0.25 for GREEN's error count. CREPE reached 0.74, 0.50 and 0.27, respectively. CRIMSON's error count reached 0.74, 0.56 and 0.18, giving the highest correlation on RadEval (Table~\ref{tab:tau}, left). On ReXVal and RadEval, GREEN, CRIMSON and OCHRE scores correlated less closely with radiologist error counts than their own error counts did. This is expected: the scores also reward matched findings, whereas these annotations count only errors. On RaTE-Eval Task~1, however, the radiologist error score is normalised by the number of potential errors~\cite{zhao-etal-2024-ratescore}, and metric scores correlated more closely with it than error counts did.

\subsection{Agreement with radiologists on matched findings}\label{sec:results_matches}

We tested whether OCHRE and GREEN identify the same matched findings as radiologists, and whether OCHRE correctly labels these findings as normal or abnormal. For this, we created RadEval-MF, which adds radiologist annotations of 324 matched findings to 208 report pairs from RadEval~\cite{xu-etal-2025-radeval} (Section~\ref{sec:radevalmf}). We compared the evaluators with these annotations at two levels: the number of matched findings per pair, and the individual findings after automatic one-to-one alignment with the radiologists' marked spans. Both levels are needed because a correct count does not imply that the right findings were matched.

OCHRE and GREEN showed similar agreement with radiologists on matched-finding counts (Table~\ref{tab:matched_finding_evaluation}): both had a mean absolute error of 0.68, with exact-count accuracies of 0.46 and 0.47, respectively. OCHRE also counted normal and abnormal matches separately (mean absolute errors 0.35 and 0.43, respectively); GREEN does not provide this split.

For total matched-finding counts, Kendall's $\tau$ with the radiologist annotations was 0.62 for OCHRE and 0.65 for GREEN (Table~\ref{tab:tau}, MF rows). These correlations were higher than those obtained with any metric's score. For abnormal matched-finding counts, CRIMSON, which extracts only abnormal findings, had a higher correlation than OCHRE ($\tau=0.81$ against 0.64).

\begin{figure}[!b]
\centering
\includegraphics[width=\linewidth]{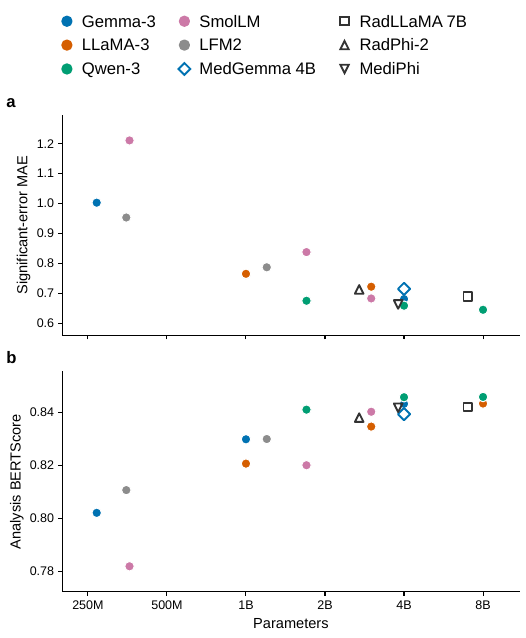}
\caption{Model size and agreement with training targets. Evaluation of 18 fine-tuned models on 10,001 internal test pairs from the original corpus, against GPT-4 analyses with GPT-OSS-120B normal/abnormal labels. (a) Mean absolute error in total clinically significant error counts (lower is better). (b) BERTScore of generated versus target OCHRE analyses (higher is better). Log x-axis; colours, model families; open symbols, domain-adapted checkpoints.}\label{fig:size}
\end{figure}

\begin{tableorg}[!t]
\centering
\tablebodyfont
\setlength{\tabcolsep}{3pt}
\renewcommand{\arraystretch}{1.12}
\caption{Agreement with radiologists and computing cost of GREEN and OCHRE. Training figures cover OCHRE models trained on the cleaned corpus. GPU hours, wall-clock time $\times$ GPUs. Measurements used H100 GPUs (94\,GB); inference used one GPU for 200 ReXVal pairs. Parentheses indicate batches of eight. Inference time is per pair; cost and emissions are per 1,000 pairs. Costs use Google Cloud's 80-GB H100 rate (13.05\,USD/hour); CO$_2$-equivalent emissions, CodeCarbon. Agreement, Table~\ref{tab:pref}; dashes, unavailable GREEN training data. All 18 models, Supplementary Table~\ref{tab:cost_all}.}\label{tab:cost}
\resizebox{\columnwidth}{!}{%
\begin{tabular}{@{}lcccc@{}}
\toprule
 & & \multicolumn{3}{c}{OCHRE (ours)} \\
\cmidrule(l){3-5}
 & GREEN & 1.7B & 4B & 8B \\
\midrule
\input{tables/main_computing_cost.tex} 
\botrule
\end{tabular}%
}
\end{tableorg}

For individual findings, identification F1 was 0.67 for both evaluators. Identification precision and recall were 0.80 and 0.58 for OCHRE, compared with 0.84 and 0.56 for GREEN. For aligned findings, OCHRE's normal/abnormal classification macro-F1 was 0.97; GREEN does not provide these labels. End-to-end F1, requiring an aligned finding and the correct label, was 0.65.

\subsection{Model size and cost}\label{sec:results_size}

Smaller evaluators could make local deployment on hospital hardware more practical. We examined how model size affected agreement and computing cost in two steps. First, we compared 18 models from six families (270M to 8B parameters), fine-tuned on the original corpus of GPT-4 GREEN analyses with GPT-OSS-120B normal/abnormal labels. Second, we compared the released Qwen-3 8B, 4B and 1.7B evaluators, trained on the cleaned corpus, on radiologist benchmarks and computing cost.

On the original corpus's internal test split (10,001 pairs), MAE for the total clinically significant error count against the model-generated targets ranged from 0.64 to 1.21 and fell with model size within each family (Fig.~\ref{fig:size}; Supplementary Table~\ref{tab:internal_mae}). The three models below 400M parameters had the highest MAEs (SmolLM 360M 1.21, Gemma-3 270M 1.00, LFM2 350M 0.95). General models with 3--8B parameters reached 0.64--0.72, compared with 0.69 for GREEN. At 1.7B, Qwen-3 had an MAE of 0.67 and SmolLM 0.84. Domain-adapted checkpoints showed no consistent advantage. MedGemma 4B had an MAE of 0.71, compared with 0.68 for its base model, Gemma-3 4B. RadPhi-2, MediPhi and RadLLaMA 7B (0.71, 0.66 and 0.69) did not outperform the best general models. BERTScore similarity between generated and target explanations generally increased with model size (Fig.~\ref{fig:size}b; Supplementary Table~\ref{tab:lex}).

Among the released OCHRE models, 8B had the best mean rank across the three preference and rating benchmarks, with the highest point estimates on GreenPref and RadPref, supporting its use as the default. The 1.7B model had higher point estimates on RaTE-Eval Task~2 and finding-level F1. Matched-finding MAEs were 0.70 and 0.64 for 4B and 1.7B, respectively, against 0.68 for 8B (Tables~\ref{tab:pref}--\ref{tab:matched_finding_evaluation}).

On 200 ReXVal pairs, using one NVIDIA H100 GPU (94\,GB), the 8B evaluator took 8.33 seconds per pair, compared with 5.96 for GREEN and 6.29 for the 1.7B evaluator. In batches of eight, the 8B evaluator and GREEN took 1.67 and 1.33 seconds per pair, respectively (Table~\ref{tab:cost}). Output length and model family may help explain the timing differences. In the separate evaluation of models trained on the original corpus, using 1,194 pairs, RadLLaMA 7B, GREEN's base model, took 7.28 seconds per pair when trained to generate the additional finding labels, compared with 6.10 for GREEN. Qwen-3 8B took 8.80 seconds, compared with 6.09 for LLaMA-3 8B (Supplementary Table~\ref{tab:cost_all}). The smaller evaluators mainly saved training compute (22.7 and 48.1 GPU hours for 1.7B and 4B, compared with 72.7 for 8B).

\section{Discussion}\label{sec:discussion}

OCHRE makes the relative credit for normal and abnormal findings explicit and calibrates it against radiologist judgement. Upweighting abnormal findings improved agreement across three public preference and rating benchmarks, with gains from both the evaluator and revised scoring. OCHRE had the lowest mean rank and higher observed agreement than GREEN on all three. Its error counts agreed with radiologists similarly to GREEN's on ReXVal and RaTE-Eval Task~1 and more closely on RadEval.

Reports often consist largely of routine normal statements. With GREEN's scoring formula, a candidate reproducing them but omitting the relevant abnormality can outscore one that reports it (Fig.~\ref{fig:overview}a), contrary to the radiologist preference in our RadJudge example. Removing normal credit entirely gives zero to every candidate without a matched abnormality, preventing discrimination for references without abnormalities; agreement dropped sharply at $w=1$. Similar agreement for $w$ between 0.6 and 0.8 supports reduced credit without requiring one exact value. Reduced credit for normal findings is also used by POLAR, an anatomy-conditioned report evaluator with radiologist-informed scoring weights~\cite{buess-etal-2026-polar}. POLAR tested equal weighting and sensitivity to weight changes; OCHRE systematically calibrates these weights against radiologist ratings. Counting normal-statement errors changed calibration agreement little and worsened RadEval error-count MAE (2.10 against 1.56), supporting OCHRE's treatment of these errors as unpenalised. Calibration retained GREEN's unit error weights; removing the penalty for missed abnormalities reduced agreement on the calibration split. Rank-based calibration determines relative error weights, because uniformly scaling all penalties preserves rankings; the overall penalty scale remains GREEN's.

CRIMSON's severity weighting captures differences in the clinical consequences of errors, which is particularly useful for evaluating triage systems~\cite{baharoon2026crimson}. Comprehensive report evaluation should also account for relevant normal findings and abnormalities that do not require immediate action. OCHRE therefore retains credit for both normal and abnormal findings, while giving abnormalities greater weight. CRIMSON's rubric targets chest radiographs, whereas GREEN's and OCHRE's prompts are not modality-specific. On RaTE-Eval Task~2, OCHRE had higher agreement than CRIMSON's released MedGemma 4B model ($\tau=0.49$ against 0.25), but model, training and scoring differences prevent attributing this gap solely to the rubric.

No metric led every benchmark, and GreenPref and RadPref favoured different weights. Report source, annotation protocol and participating radiologists differ, preventing attribution to institutional preferences alone. Weights should accompany scores; OCHRE's labelled outputs allow recalibration against local ratings without rerunning the evaluator. Reporting styles with substantially more normal findings may require such recalibration. Normal matches can still outweigh missed abnormalities: with ten normal and two abnormal reference findings, a candidate reproducing all normal findings but neither abnormality scores 0.71, above one reporting only one abnormality (0.60), although neither introduces false findings. Abnormal-finding recall makes this difference explicit: the higher-scoring candidate reports neither abnormality, whereas the lower-scoring candidate reports one. Across a dataset, OCHRE-R measures the proportion of reference abnormalities correctly reported. Further evaluation should assess this effect in longer computed tomography and magnetic resonance reports, using datasets such as CT-RATE, Merlin and MR-RATE~\cite{hamamci2026generalist,blankemeier2026merlin,mrrate2026}. Recent work also highlights the sensitivity of report-evaluation metrics to how normal findings are reported~\cite{jeong2026reporting}.

RadEval-MF extends RadEval's error annotations~\cite{xu-etal-2025-radeval} with 324 matched findings linked to text spans and labelled normal or abnormal, distinguishing correct counts from correct identification and classification. By linking matches to text spans, RadEval-MF allows future evaluators to be assessed on which findings they recognise, rather than only whether their aggregate scores agree with radiologists. OCHRE and GREEN both achieved identification F1 of 0.67. OCHRE's precision was relatively high (0.80), but recall was lower (0.58), making missed matches the main limitation. For identified and aligned matches, OCHRE reliably classified findings as normal or abnormal (macro-F1 0.97); end-to-end F1 was 0.65.

The examples show two reasons for reduced identification F1 (Supplementary Figs.~\ref{sfig:mf_agreement}--\ref{sfig:mf_granularity}). OCHRE sometimes leaves a finding described in both reports out of its analysis. In other cases, it recognises shared content but represents it differently: it identifies a pacemaker lead-count discrepancy without listing the pacemaker as a match, or splits one combined normal annotation into several findings. The former receives no matching credit; in the latter, one-to-one alignment credits only one item. Identification F1 can therefore decrease even when OCHRE recognises the shared clinical content. GREEN's matching rules and GPT-4-generated training targets may leave unclear which findings to list as matches and when to group them; more explicit instructions could improve consistency. CRIMSON's detailed matching rules and GPT-5.2-based annotation pipeline may contribute to its stronger abnormal-count correlation ($\tau=0.81$ against 0.64). Their contributions cannot be separated here, and its training annotations are not publicly available for direct comparison.

All evaluators run locally, allowing reports to remain within the institution. Across the 18-model comparison, agreement with synthetic training targets generally improved with model size, with smaller gains among the larger models and poorer performance below 400M parameters. Medical or radiology adaptation offered no consistent advantage over general-purpose backbones after task fine-tuning. The 1.7B evaluator used about a third of the 8B model's training compute, with inference costs close to GREEN's, offering a practical option where resources are limited. Faster model architectures could reduce inference costs further.

Beyond evaluation, OCHRE could also serve as a training reward. Report-generation models trained with supervised fine-tuning can favour generic normal templates while under-reporting abnormalities~\cite{maye2026generating}. Using OCHRE within reinforcement learning, where report-generation metrics already serve as rewards~\cite{roschewitz2026radagent}, could encourage correctly reported abnormalities while penalising errors. This could bring generated reports closer to radiologists' preferences, but remains to be tested.

Training is predominantly on chest radiograph reports; evidence for other modalities comes only from RaTE-Eval, limiting generalisation. Within RaTE-Eval Task~2, OCHRE correlated with radiologist ratings across all four modality groups ($\tau=0.41$--$0.52$). Weights were calibrated only on its training split; GreenPref, RadPref and the RaTE-Eval Task~2 test split were excluded.

The training targets combine GPT-4 analyses with GPT-OSS-120B labels, so either model's errors can propagate. RadEval-MF used one radiologist annotation per pair and automatically aligned evaluator outputs; both may affect finding-level agreement. Multiple annotations per pair would allow agreement between radiologists to be measured.

These results support giving abnormal findings greater credit while retaining normal findings in report evaluation. RadEval-MF complements score-level evaluation by testing which shared findings evaluators recognise.

\FloatBarrier

\section{Methods}\label{sec:methods}

\subsection{Study design}
OCHRE is a reference-based evaluator: a fine-tuned language model compares a candidate report with a reference report and returns a structured analysis. We assessed its outputs against its training targets, GPT-4 analyses with GPT-OSS-120B normal and abnormal labels, and against radiologist annotations of reference--candidate report pairs from seven benchmarks (Section~\ref{sec:benchmarks}).

\begin{figure}[!b]
\begin{promptbox}[prompt ochre,unbreakable,width=\linewidth,top=4bp,bottom=4bp,fontupper=\fontencoding{T1}\fontfamily{phv}\fontsize{7.2bp}{9.4bp}\selectfont\raggedright]{OCHRE response structure}
\textbf{[Explanation]:}\\
<Explanation>\\[2pt]
\textbf{[Clinically Significant Errors]:}\\
\mbox{(a) False report of a finding in the candidate}\\
\hspace*{1em}-- \textcolor{nrm}{\textbf{Normal findings}}\\
\hspace*{1em}-- \textcolor{abn}{\textbf{Abnormal findings}}\\
\mbox{(b) Missing a finding present in the reference}\\
\hspace*{1em}-- \textcolor{nrm}{\textbf{Normal findings}}\\
\hspace*{1em}-- \textcolor{abn}{\textbf{Abnormal findings}}\\
\mbox{(c) Misidentification of a finding's anatomic location/position}\\
\mbox{(d) Misassessment of the severity of a finding}\\
\mbox{(e) Mentioning a comparison that isn't in the reference}\\
\mbox{(f) Omitting a comparison detailing a change from a prior study}\\[2pt]
\textbf{[Clinically Insignificant Errors]:}\\
(a)--(f)\\[2pt]
\textbf{[Matched Findings]:}\\
<Matched findings>\\
\hspace*{1em}-- \textcolor{nrm}{\textbf{Normal findings}}\\
\hspace*{1em}-- \textcolor{abn}{\textbf{Abnormal findings}}
\end{promptbox}
\caption{OCHRE response structure. GREEN's sections and six error categories are retained; matched findings and clinically significant false and missing findings are additionally split into normal and abnormal groups.}\label{fig:format}
\end{figure}

OCHRE builds on GREEN~\cite{ostmeier2024green}, which returns an explanation, clinically significant and insignificant errors, and matched findings. OCHRE takes its six error categories from GREEN: (a) false findings, (b) missing findings, (c) incorrect anatomic location or position, (d) incorrect severity, (e) unsupported comparison with a prior study and (f) omitted comparison describing a change. Whether an error is clinically significant is not defined by explicit criteria; the distinction is made by the annotating model, GPT-4 in GREEN's training targets, and learned by the evaluator. OCHRE keeps these sections and categories and adds a normal or abnormal label to each matched finding and to each significant error of types (a) and (b); categories (c)--(f) keep their counts without labels (Fig.~\ref{fig:format}).

\subsection{Training data}\label{sec:trainingdata}
\begin{figure}[t]
\centering
\includegraphics[width=\linewidth]{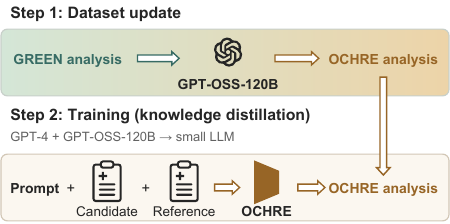}
\caption{Construction of OCHRE training targets and evaluators. GPT-4 GREEN analyses are augmented with normal/abnormal labels from GPT-OSS-120B; open-weight models are fine-tuned to generate the extended analysis from a reference and candidate report.}\label{fig:pipeline}
\end{figure}

We used the training corpus of GREEN~\cite{ostmeier2024green}: its reference--candidate pairs and GPT-4~\cite{openai2023gpt4} analyses, with GREEN's published split into 80,004 training, 10,001 validation and 10,001 internal test pairs (Fig.~\ref{fig:pipeline}).

\suppressfloats[t]

We then labelled each matched finding and each significant false or missing finding of the GPT-4 analyses as normal or abnormal with the open-weight GPT-OSS-120B~\cite{agarwal2025gpt}, which saw both reports and the finding (prompt in Supplementary Note~\hyperref[snote1]{1}); the findings themselves were not changed. Normal findings are normal anatomy, absence of disease or explicitly normal statements; abnormal findings include pathology, trauma, medical devices and postsurgical changes.

We refer to this labelled corpus as the original corpus. We cleaned all three splits (Supplementary Table~\ref{tab:dataset}). Pairs were excluded if either report matched a report from any benchmark, RadJudge or the RaTE-Eval Task~2 calibration split after lowercasing and collapsing whitespace. We also excluded pairs with failed labelling, invalid headers or section formatting, count--list mismatches, or incomplete or inconsistent labels. Labels had to cover the listed findings exactly, with normal and abnormal counts summing to each total. The cleaned training and validation splits contain 69,126 and 8,685 pairs. The 8,641 cleaned test pairs are described only in Supplementary Table~\ref{tab:dataset}; all internal test results used the original 10,001 pairs for comparability across models.

In the cleaned training targets (Supplementary Table~\ref{tab:dataset}), matched normal and abnormal findings were similarly frequent (1.03 and 0.99 per pair), whereas abnormal findings dominated false findings (0.93 against 0.20) and missing findings (1.27 against 0.27).

\subsection{Evaluator training and inference}
We fine-tuned 18 open-weight models of 270M--8B parameters from six families (Gemma-3, LLaMA-3, Qwen-3, SmolLM, LFM2 and Phi)~\cite{team2025gemma,grattafiori2024llama,team2025qwen3,allal2025smollm2,amini2025lfm2}, including the domain-adapted MedGemma 4B~\cite{sellergren2025medgemma}, MediPhi~\cite{corbeil-etal-2025-modular}, RadPhi-2 and RadLLaMA 7B (base checkpoints in Supplementary Table~\ref{tab:base_models}). Each input combined the OCHRE prompt (Supplementary Note~\hyperref[snote2]{2}) with a reference and candidate report as a single user message in the model's chat template; the target was the labelled analysis (Fig.~\ref{fig:pipeline}, step~2; example in Supplementary Note~\hyperref[snote3]{3}).

Full fine-tuning used Axolotl~\cite{axolotl} (v0.12.2) and next-token prediction, with loss computed only on the target analysis. Each model was trained once per corpus with AdamW, a peak learning rate of $2\times10^{-5}$, 5\% linear warm-up and cosine decay, weight decay 0.1, an effective batch size of 2,048, at most 10 epochs, a maximum sequence length of 2,048 tokens and bfloat16 precision. Training used two or four NVIDIA H100 GPUs (94\,GB each), depending on model size, with per-device batch size and gradient accumulation adjusted to maintain the effective batch size (Supplementary Table~\ref{tab:base_models}). We selected the checkpoint with the lowest validation loss, evaluated every 25 steps.

The 18-model comparison used the original corpus. Qwen-3 was selected for its strong agreement with the training targets on the internal test split (Fig.~\ref{fig:size}); radiologist benchmarks did not inform this choice. The released Qwen-3 1.7B, 4B and 8B evaluators were retrained with unchanged settings on the cleaned corpus and evaluated on the radiologist benchmarks; OCHRE denotes the 8B evaluator.

Inference used Hugging Face \texttt{transformers} with greedy decoding and at most 2,048 new tokens. Qwen-3 thinking mode was disabled. Outputs were parsed into counts.

\subsection{Score}
The score uses matched-finding and clinically significant error counts from the evaluator's analysis (Fig.~\ref{fig:format}); as in GREEN, clinically insignificant errors do not contribute. Let $M_a$ and $M_n$ denote the numbers of matched abnormal and normal findings, $\mathrm{FP}_a$ and $\mathrm{FN}_a$ the numbers of clinically significant false (a) and missing (b) abnormal findings, and $E_c,\dots,E_f$ the significant error counts of categories (c)--(f). The score is
\begin{align}
\mathrm{OCHRE} &= \frac{M_w}{M_w+E_w},\label{eq:green2}\\
M_w &= 2w\,M_a+2(1-w)\,M_n,\label{eq:matched}\\
E_w &= \begin{aligned}[t]
&\alpha_{\mathrm{FP}}\mathrm{FP}_a+\alpha_{\mathrm{FN}}\mathrm{FN}_a\\
&+\gamma(E_c+E_d)+\delta(E_e+E_f),
\end{aligned}\label{eq:errors}
\end{align}
where $w\in[0,1]$ sets the credit for abnormal relative to normal matches (the two credit weights average one) and $\alpha_{\mathrm{FP}}$, $\alpha_{\mathrm{FN}}$, $\gamma$ and $\delta$ weight the error types. False and missing normal findings (errors in normal statements) do not contribute to $E_w$. GREEN's scoring formula is recovered by including these normal-statement errors in the significant error count with weight $2(1-w)$, setting the matched-finding weight $w=0.5$ and all error weights to one. With the calibrated weights ($w=0.75$, all error weights~one),
\begin{equation}
\begin{aligned}
\mathrm{OCHRE}&=\frac{M}{M+\mathrm{FP}_a+\mathrm{FN}_a+\sum_{i=c}^{f}E_i},\\
M&=1.5\,M_a+0.5\,M_n.
\end{aligned}\label{eq:final}
\end{equation}

As in GREEN, a stated matched-finding total of zero gives a score of zero. The score is also zero if $M_w=0$ or $M_w+E_w=0$, including $w{=}1$ with only normal matches.

Summing abnormal-finding counts across report pairs yields dataset-level precision (OCHRE-P), recall (OCHRE-R) and F1 (OCHRE-F1), analogous to micro-averaged classification metrics. GREEN's counts combine normal and abnormal findings and therefore do not support these abnormal-only measures. Here, $\mathrm{TP}_a$, $\mathrm{FP}_a$ and $\mathrm{FN}_a$ are dataset totals for matched, false and missing abnormal findings:
\begin{equation}
\begin{aligned}
\text{OCHRE-P}&=\frac{\mathrm{TP}_a}{\mathrm{TP}_a+\mathrm{FP}_a},\\
\text{OCHRE-R}&=\frac{\mathrm{TP}_a}{\mathrm{TP}_a+\mathrm{FN}_a},\\
\text{OCHRE-F1}&=\frac{2\mathrm{TP}_a}{2\mathrm{TP}_a+\mathrm{FP}_a+\mathrm{FN}_a}.
\end{aligned}\label{eq:f1}
\end{equation}
These summaries describe abnormal-finding agreement with reference reports, not overall report quality, and exclude location, severity and comparison errors.

\subsection{Weight calibration}
Weights were calibrated only on the official RaTE-Eval Task~2 training split~\cite{zhao-etal-2024-ratescore} (\nTrainPairs{} candidate--reference pairs), maximising Kendall's $\tau_b$ between Qwen-3 8B (OCHRE) scores and radiologist quality ratings. Experiment~1 tested $w=0$ to 1 in steps of 0.05 with unit error weights (Fig.~\ref{fig:weight}a).

Experiment~2 fixed the selected $w$ and varied each of $\alpha_{\mathrm{FP}}$, $\alpha_{\mathrm{FN}}$, $\gamma$ and $\delta$ over $\{0,\tfrac14,\tfrac12,1,2,4\}$, keeping the others at one (Fig.~\ref{fig:weight}b). The final score kept all error weights at one.

GreenPref, RadPref and the RaTE-Eval Task~2 test split were excluded from calibration. The calibrated weights were also applied to the 4B and 1.7B evaluators. Weights affect scoring, not the evaluator's error counts or matched findings.

\subsection{RadEval-MF}\label{sec:radevalmf}
RadEval-MF adds matched-finding annotations to 208 reference--candidate report pairs from RadEval~\cite{xu-etal-2025-radeval}. Each reference was paired with its first candidate (``prediction~1''), without further sampling or exclusions. The other benchmarks used here record counts, ratings or preferences; RadEval-MF marks matching spans in both reports and labels them normal or abnormal.

The references comprise 148 findings sections and 60 impression sections from MIMIC-CXR~\cite{johnson2019mimic}, ReXGradient-160K~\cite{zhang2025rexgradient} and CheXpert Plus~\cite{chambon2024chexpert}. The benchmark contains 324 matched findings: 156 normal and 168 abnormal (Table~\ref{tab:mf_stats}). Matches were present in 158 pairs and absent in 50. Findings sections contained 267 matches; impression sections contained 57, including 44 abnormal matches.

Each pair was annotated by one of two radiologists: a board-certified radiologist with nine years of experience (99 pairs) and a radiologist with five years of experience (109 pairs). Annotators received only the reference and candidate reports and the annotation guideline written by the board-certified radiologist. Annotation used a browser-based tool in two stages (Supplementary Figs.~\ref{sfig:ui1} and~\ref{sfig:ui2}).

First, radiologists marked corresponding character spans for findings shared by both reports. A match could contain several disjoint spans and did not require identical wording. The guideline addressed paraphrases, laterality, diagnostic specificity and support devices: a unilateral candidate statement could match a bilateral reference statement, but not conversely; changes in clinically relevant device position were not accepted as matches; and an absent finding was matched only when the reference explicitly described its absence. Pairs without shared findings were kept as \mbox{valid zero-match cases}.

Second, the radiologists labelled each match as normal or abnormal with its spans fixed. Devices, tubes and implants were labelled abnormal regardless of position; borderline findings, findings attributed to low inspiration and degenerative osseous changes were labelled normal. The dataset is released with the annotation tool and guidelines written by the board-certified radiologist, enabling further annotation.

\subsection{Benchmarks}\label{sec:benchmarks}
We used six existing radiologist-annotated benchmarks from five studies and our matched-finding benchmark RadEval-MF (Section~\ref{sec:radevalmf}). Preferences and quality ratings came from GreenPref~\cite{ostmeier2024green} (52 report pairs, two radiologists), RadPref~\cite{baharoon2026crimson} (100 pairs, three radiologists) and the test split of RaTE-Eval Task~2~\cite{zhao-etal-2024-ratescore} (370 pairs; mainly computed tomography, magnetic resonance imaging and ultrasound reports). Error annotations came from ReXVal~\cite{yu2023radiology} (200 pairs, error counts averaged over six radiologists), RadEval~\cite{xu-etal-2025-radeval} (624 pairs, one of two radiologists per reference) and the test split of RaTE-Eval Task~1~\cite{zhao-etal-2024-ratescore} (441 sentence pairs; errors divided by potential errors). A RadJudge case~\cite{baharoon2026crimson} serves only as a worked example (Supplementary Fig.~\ref{fig:qualitative}).

\begin{tableorg}[!t]
\centering
\tablebodyfont
\setlength{\tabcolsep}{3pt}
\renewcommand{\arraystretch}{1.12}

\caption{Composition of RadEval-MF (208 RadEval report pairs). Matched findings, findings shared by reference and candidate, marked as text spans in both reports and labelled normal or abnormal. Multi-span, a matched finding marked with several disjoint spans. Ref./cand., reference/candidate.}
\label{tab:mf_stats}

\begin{tabular*}{\columnwidth}{@{\extracolsep{\fill}}lccc@{}}
\toprule
 & Findings & Impression & Total \\
\midrule
\input{tables/table7_radevalmf_composition_a.tex} 
\botrule
\end{tabular*}

\par\medskip

\begin{tabularx}{\columnwidth}{
  @{}>{\raggedright\arraybackslash}Xr@{}
}
\toprule
\multicolumn{2}{@{}l}{\textit{Overall statistics}} \\
\midrule
\input{tables/table7_radevalmf_composition_b.tex} 
\botrule
\end{tabularx}
\end{tableorg}

\subsection{Evaluation measures}
For preferences and ratings, the endpoints were pairwise accuracy with half credit for ties (GreenPref), Kendall's $\tau_\Delta$ between metric and rating differences (RadPref) and Kendall's $\tau$ with quality ratings (RaTE-Eval Task~2). Mean rank is a descriptive average of ranks from unrounded scores (1, best; ties share ranks), weighting benchmarks equally regardless of sample size. We rank one primary configuration per metric, excluding scoring and model-size ablations; scores are displayed to two decimals.

For error annotations, we report Kendall's $\tau$ between each output (score or the evaluator's error count, EC) and the radiologists' error counts (ReXVal, RadEval) or error score (RaTE-Eval Task~1). On ReXVal and RadEval, we also report the MAE of the total clinically significant error count and the exact-count accuracy per category (the share of pairs with equal rounded counts).

On RadEval-MF, the predicted numbers of total, normal and abnormal matched findings were compared with the annotations using MAE, exact-count accuracy and Kendall's $\tau$. At the finding level, GPT-OSS-120B aligned each evaluator's matched findings one-to-one with the radiologists' matches of the same pair. Identification F1 ignores the label, classification macro-F1 evaluates the label of aligned findings, and end-to-end F1 requires both alignment and the correct~label.

On the internal test split of the original corpus (10,001 pairs), outputs were compared with the target annotations using count MAE and explanation similarity (BERTScore, ROUGE-L and sentence-level BLEU-4; Supplementary Table~\ref{tab:lex}); this measures reproduction of the targets, not agreement with radiologists.

Confidence intervals are 95\% percentile bootstrap intervals (1,000 resamples). We resampled whole studies on ReXVal and whole references on RadEval and RaTE-Eval, keeping their candidates together to account for dependence. We resampled report pairs on RadEval-MF and preference items on GreenPref and RadPref.

\subsection{Baselines}
We compared OCHRE with general NLP metrics (BLEU, ROUGE, BERTScore)~\cite{papineni-etal-2002-bleu,lin2004rouge,zhang2019bertscore}, clinically specialised metrics (CheXbert, RadGraph, RadCliQ-v1, RaTEScore, SRRBert, RadEval BERTScore and CREPE)~\cite{smit-etal-2020-combining,yu2023evaluating,zhao-etal-2024-ratescore,xu-etal-2025-radeval,delbrouck2025automated,cho-etal-2025-crepe} and the generative LLM-based metrics GREEN and CRIMSON~\cite{ostmeier2024green,baharoon2026crimson}. Baselines were computed with the RadEval framework~\cite{xu-etal-2025-radeval} or the original implementations. CRIMSON was run locally with its released MedGemma 4B model instead of the GPT-5.2 API, so all CRIMSON values refer to this open-weight model.

\subsection{Computing cost}
We report inference time, cost and emissions, as in prior work~\cite{moll-etal-2025-structuring}. Table~\ref{tab:cost} reports parameter counts, training cost, agreement and inference cost for GREEN and the three released OCHRE evaluators. Inference time is the mean end-to-end wall-clock time per pair (prompt construction, greedy generation and parsing) over the 200 ReXVal pairs on one NVIDIA H100 GPU (94\,GB) with Hugging Face \texttt{transformers} and 16-bit weights, without a dedicated serving engine, for single pairs and batches of eight. Timing used released Hugging Face models after three warm-up batches. Inference energy was measured with CodeCarbon~\cite{lacoste2019quantifying} and converted to emissions using the German grid average (0.381\,kg CO$_2$-eq.\ per kWh). Cost is based on the Google Cloud on-demand price (\url{https://cloud.google.com/products/calculator}) of the closest instance, one H100 with 80\,GB (\texttt{a3-highgpu-1g}, 13.05\,USD per hour, October 2026). Training cost is given in GPU hours (wall-clock time $\times$ number of GPUs) of the runs on the cleaned corpus, with energy and emissions measured by CodeCarbon. Supplementary Table~\ref{tab:cost_all} gives the training and inference cost of all 18 models fine-tuned on the original corpus, with inference timed for single pairs over the 1,194 pairs of ReXVal, RadEval, GreenPref, RadPref and RadJudge.

\subsection{Ethics statement}
This study used exclusively existing, de-identified radiology report datasets accessed under their applicable data-use agreements (including PhysioNet credentialing for MIMIC-derived data). No new patient data were collected and no patients were recruited or contacted. The additional matched-finding annotations for RadEval-MF were created by two radiologist co-authors (T.-T.N. and H.M.S.) as part of the research team rather than as recruited human participants.

\subsection{Use of generative AI}
Claude Opus 5.5 (Anthropic) and Astra (OpenAI) were used under the authors' supervision to draft and edit text and write code.

\backmatter

\bmhead{Supplementary information}
Supplementary Tables~\ref{tab:weights} and~\ref{tab:task2_modality} report weighting experiments and RaTE-Eval Task~2 results by modality. On the original internal test split, Supplementary Table~\ref{tab:internal_mae} compares GREEN and the 18 fine-tuned models with training count targets; Supplementary Table~\ref{tab:lex} compares the 18 models' generated analyses with GPT-4 target analyses. Supplementary Table~\ref{tab:cost_all} reports training and inference costs for GREEN and the 18 models; Supplementary Tables~\ref{tab:dataset} and~\ref{tab:base_models} describe the training data and base models. Supplementary Fig.~\ref{fig:qualitative} presents the RadJudge worked example; Supplementary Figs.~\ref{sfig:ui1} and~\ref{sfig:ui2} show the annotation interface, and Supplementary Figs.~\ref{sfig:mf_agreement}--\ref{sfig:mf_granularity} illustrate agreement and disagreements with RadEval-MF annotations. Supplementary Notes~\hyperref[snote1]{1}--\hyperref[snote3]{3} give the classification and evaluator prompts and an example target.

\bmhead{Data availability}
RadEval-MF matched-finding annotations, the annotation tool and annotation guidelines are available on GitHub (\url{https://github.com/lbuess/OCHRE/tree/main/annotation_app}). We release only our annotations of RadEval report pairs; reference report text originates from MIMIC-CXR, CheXpert Plus and ReXGradient-160K and must be obtained separately under the applicable licences and access conditions. The report pairs are also available from RadEvalExpertDataset on Hugging Face (\url{https://huggingface.co/datasets/IAMJB/RadEvalExpertDataset}). ReXVal is available on PhysioNet (\url{https://physionet.org/content/rexval-dataset/1.0.0/})~\cite{yu2023radiology}, RaTE-Eval Tasks~1 and~2 on Hugging Face (\url{https://huggingface.co/datasets/Angelakeke/RaTE-Eval})~\cite{zhao-etal-2024-ratescore}, and RadPref and RadJudge in the CRIMSON repository (\url{https://github.com/rajpurkarlab/CRIMSON/tree/main})~\cite{baharoon2026crimson}. GREEN's training corpus is available on Hugging Face (\url{https://huggingface.co/datasets/StanfordAIMI/GREEN})~\cite{ostmeier2024green}. MIMIC-derived data require PhysioNet credentialing~\cite{pollard2026physionet}. GreenPref was obtained from the GREEN authors on request. The OCHRE training corpus is not redistributed because it contains MIMIC-derived reports; normal/abnormal labels can be generated from GREEN's corpus using the prompt in Supplementary Note~\hyperref[snote1]{1}.

\bmhead{Code availability}
The OCHRE code is available on GitHub (\url{https://github.com/lbuess/OCHRE}), and the 1.7B, 4B and 8B evaluator weights on Hugging Face (\url{https://huggingface.co/collections/lbuess/ochre}).

\bmhead{Acknowledgements}
The authors gratefully acknowledge the scientific support and HPC resources provided by the Erlangen National High Performance Computing Center (NHR@FAU) of the Friedrich-Alexander-Universit\"at Erlangen-N\"urnberg (FAU). The hardware is partially funded by the German Research Foundation (DFG).

\bmhead{Author contributions}
L.B. conceived and designed the study, developed the method, performed all experiments and analyses, and wrote the manuscript. T.-T.N. wrote the annotation guideline, annotated reports as a radiologist and contributed to the analysis of the metrics. H.M.S. annotated reports as a radiologist. T.A.-V. contributed to the study design. P.A.P.-T. and T.A.-V. substantively revised the manuscript. A.M. supervised the study and contributed to the study design. All authors approved the final manuscript.

\bmhead{Competing interests}
All authors declare no financial or non-financial competing interests.

\setlength{\bibsep}{0.4em}
\bibliography{references}
\onecolumn
\setcounter{table}{0}\setcounter{figure}{0}\renewcommand{\theHtable}{S\arabic{table}}\renewcommand{\theHfigure}{S\arabic{figure}}
\renewcommand{\tablename}{Supplementary Table}
\makeatletter\setlength{\@fptop}{0pt}\setlength{\@fpsep}{20pt plus 1fil}\setlength{\@fpbot}{0pt plus 1fil}\makeatother
\renewcommand{\figurename}{Supplementary Fig.}

\section*{Supplementary Information}
\noindent\textbf{Calibrating the weight of normal and abnormal findings in radiology report evaluation}\\
Lukas Buess, Tri-Thien Nguyen, Hannah Marie Schuster, Paula Andrea Perez-Toro, Tomas Arias-Vergara, Andreas Maier

\subsection*{Supplementary Tables}

\begin{table*}[!htbp]
\centering
\tablebodyfont
\setlength{\tabcolsep}{4pt}
\renewcommand{\arraystretch}{1.12}
\caption{Weighting experiments for OCHRE (ours; Qwen-3 8B), corresponding to Fig.~\ref{fig:weight}. Calibration used only the RaTE-Eval Task~2 training split. Brackets, 95\% bootstrap confidence intervals for all four datasets. Experiment~1 varies the credit for matched findings; Experiment~2 changes one error weight of equation~\eqref{eq:errors} at a time.}\label{tab:weights}
\begin{tabular*}{\textwidth}{@{\extracolsep{\fill}}lcccc@{}}
\toprule
Setting & \makecell{RaTE2 train $\tau$ $\uparrow$\\(calibration)} & \makecell{GreenPref\\acc $\uparrow$} & \makecell{RadPref\\$\tau_\Delta$ $\uparrow$} & \makecell{RaTE2 test\\$\tau$ $\uparrow$} \\
\midrule
\input{tables/supp_table1_weighting.tex} 
\botrule
\end{tabular*}
\end{table*}

\begin{table}[!htbp]
\centering
\tablebodyfont
\setlength{\tabcolsep}{6pt}
\renewcommand{\arraystretch}{1.12}
\caption{Agreement with radiologists on the RaTE-Eval Task~2 test split by imaging modality. Kendall's $\tau$ between metric scores and radiologist ratings, with 95\% bootstrap confidence intervals from 1,000 resamples of references. Calibrated weights were held fixed. CT includes CT angiography; MRI includes MR angiography and venography; X-ray includes mammography (7 pairs). \textbf{Bold}: higher point estimate in each row; differences were not formally tested.}\label{tab:task2_modality}
\begin{tabular*}{0.72\textwidth}{@{\extracolsep{\fill}}lrcc@{}}
\toprule
Modality & Report pairs & GREEN & OCHRE (ours) \\
\midrule
\input{tables/supp_table7_task2_by_modality.tex} 
\botrule
\end{tabular*}
\end{table}

\begin{figure*}[!tp]
\centering
{\fontencoding{T1}\fontfamily{phv}\fontsize{6.9bp}{9.6bp}\selectfont\color{exampleink}
\newcommand{\figthreescore}[2]{{\setlength{\fboxsep}{1pt}%
  \colorbox{#1}{\strut\textbf{#2}}}}

\begin{minipage}[t]{\textwidth}
\vspace{0pt}
\begin{qpanel}[before skip=0pt,after skip=0pt]{a\quad RadJudge case: normal-finding handling}
\begin{tabularx}{\linewidth}{@{}>{\bfseries}p{1.45cm}>{\raggedright\arraybackslash}X@{}}
Reference & \spa{2\,cm nodule in left lower lobe.} \spn{No infiltrations or effusion.} \spn{Normal heart and mediastinum.}\\[3pt]
Candidate 1 & \spn{No infiltrations or effusion.} \spn{Normal heart and mediastinum.}\\[3pt]
Candidate 2 & \spa{2\,cm nodule in the left lower lobe.}\quad\tagpref{preferred by radiologists}\\
\end{tabularx}
\end{qpanel}
\end{minipage}

\par\vspace{4pt}\noindent
\begin{minipage}[t]{0.485\textwidth}
\vspace{0pt}
\begin{qpanel}[equal height group=figthreeanalyses,before skip=0pt,after skip=0pt]{b\quad GREEN analysis (RadLLaMA 7B)}
\begin{tabularx}{\linewidth}{@{}>{\raggedright\arraybackslash}p{1.45cm}>{\raggedright\arraybackslash}X@{}}
\multicolumn{2}{@{}l@{}}{\makebox[\linewidth][l]{\textbf{Candidate 1}\hfill\figthreescore{examplescoreback}{0.67}}}\\[2pt]
Missing & 2\,cm nodule in left lower lobe\tagstrut\\
Matched & No infiltrations or effusion\tagstrut\\
        & Normal heart and mediastinum\tagstrut\\[3pt]
\arrayrulecolor{exampleborder}\hline\arrayrulecolor{exampleink}
\noalign{\vspace{3pt}}
\multicolumn{2}{@{}l@{}}{\makebox[\linewidth][l]{\textbf{Candidate 2}\hfill\strut 0.33}}\\[2pt]
Missing & No infiltrations or effusion\tagstrut\\
        & Normal heart and mediastinum\tagstrut\\
Matched & 2\,cm nodule in the left lower lobe\tagstrut\\
\end{tabularx}
\end{qpanel}
\end{minipage}\hspace{0.03\textwidth}%
\begin{minipage}[t]{0.485\textwidth}
\vspace{0pt}
\begin{qpanel}[example ochre,equal height group=figthreeanalyses,before skip=0pt,after skip=0pt]{c\quad OCHRE analysis (Qwen-3 8B)}
\begin{tabularx}{\linewidth}{@{}>{\raggedright\arraybackslash}p{1.45cm}>{\raggedright\arraybackslash}X@{}}
\multicolumn{2}{@{}l@{}}{\textbf{Candidate 1}}\\[2pt]
\multicolumn{2}{@{}l@{}}{GREEN scoring: \figthreescore{examplescoreback}{0.67}\quad OCHRE scoring: 0.50}\\[3pt]
Missing & 2\,cm nodule in left lower lobe~\tagabnormal{abnormal}\\
Matched & No infiltrations or effusion~\tagnormal{normal}\\
        & Normal heart and mediastinum~\tagnormal{normal}\\[3pt]
\arrayrulecolor{exampleborder}\hline\arrayrulecolor{exampleink}
\noalign{\vspace{3pt}}
\multicolumn{2}{@{}l@{}}{\textbf{Candidate 2}}\\[2pt]
\multicolumn{2}{@{}l@{}}{GREEN scoring: 0.33\quad OCHRE scoring: \figthreescore{examplenormalback}{1.00}}\\[3pt]
Missing & No infiltrations or effusion~\tagnormal{normal}\\
        & Normal heart and mediastinum~\tagnormal{normal}\\
Matched & 2\,cm nodule in the left lower lobe~\tagabnormal{abnormal}\\
\end{tabularx}
\end{qpanel}
\end{minipage}
}
\caption{Worked example on a RadJudge case~\cite{baharoon2026crimson}. (a) Radiologists prefer Candidate~2, which reports the nodule. (b, c) Both evaluators identify the same matched and missing findings; OCHRE additionally labels them normal or abnormal. In panel c, the same OCHRE findings are scored using GREEN's formula and OCHRE's calibrated formula. GREEN scoring gives normal and abnormal matches equal credit and counts missing normal findings as errors. OCHRE scoring gives abnormal matches greater credit and excludes normal-statement errors. Bold scores indicate the higher-scoring candidate under each formula.}
\label{fig:qualitative}
\end{figure*}

\begin{table*}[!htbp]
\centering
\tablebodyfont
\setlength{\tabcolsep}{3pt}
\renewcommand{\arraystretch}{1.12}
\caption{Mean absolute error against model-generated count targets on the original internal test split (10,001 pairs). Norm./Abn., normal/abnormal split; NA, not predicted. Lower is better; values measure reproduction of the training targets, not agreement with radiologists.}\label{tab:internal_mae}
\begin{tabular*}{\linewidth}{@{\extracolsep{\fill}}lccccccccc@{}}
\toprule
Model & \multicolumn{7}{c}{Significant error count MAE $\downarrow$} & \multicolumn{2}{c}{\makecell{Matched findings\\MAE $\downarrow$}} \\
\cmidrule{2-8}\cmidrule{9-10}
& Total & (a) Norm./Abn. & (b) Norm./Abn. & (c) & (d) & (e) & (f) & Total & Norm./Abn. \\
\midrule
\input{tables/supp_table2_internal_mae.tex} 
\botrule
\end{tabular*}

\vspace{24pt}
\begin{minipage}{0.6\textwidth}
\setlength{\tabcolsep}{2pt}
\caption{Similarity of generated analyses to GPT-4 target analyses on the original internal test split (10,001 pairs; mean $\pm$ s.d.; BERTScore, ROUGE-L and sentence-level BLEU-4). Higher is better; values measure reproduction of the target analyses.}\label{tab:lex}
\begin{tabular*}{\linewidth}{@{\extracolsep{\fill}}lccc@{}}
\toprule
Model & BERTScore $\uparrow$ & ROUGE-L $\uparrow$ & BLEU $\uparrow$ \\
\midrule
\input{tables/supp_table3_explanation_similarity.tex} 
\botrule
\end{tabular*}
\end{minipage}
\end{table*}

\begin{table}[!htbp]
\centering
\footnotesize
\setlength{\tabcolsep}{4pt}
\caption{Training and inference cost of GREEN and all 18 OCHRE models (ours), fine-tuned on the original corpus. Training: GPU hours (wall-clock time $\times$ GPUs) on H100 GPUs (94\,GB), energy and CO$_2$-equivalent emissions (CodeCarbon v3.0.7; German grid average, 0.381\,kg\,CO$_2$-eq.\ per kWh; data-centre overhead not included). Inference: mean time per pair on one H100 (94\,GB) over the 1,194 benchmark pairs, single pairs. Cost as in Table~\ref{tab:cost}. Values differ slightly from Table~\ref{tab:cost}, which reports the evaluators retrained on the cleaned corpus on the 200 ReXVal pairs. Dashes, not available (GREEN was trained by its original authors). $^\dagger$Timed without the pre-allocated key--value cache used for the other Gemma-3 models; this difference may increase inference time.}\label{tab:cost_all}
\begin{tabular}{@{}lrrrrrr@{}}
\toprule
 & & \multicolumn{3}{c}{Training} & \multicolumn{2}{c}{Inference} \\
\cmidrule(lr){3-5}\cmidrule(l){6-7}
Model & Parameters & GPU hours & Energy (kWh) & CO$_2$-eq.\ (kg) & Time (s per pair) & USD per 1,000 pairs \\
\midrule
\input{tables/supp_table4_computing_cost.tex} 
\botrule
\end{tabular}
\end{table}

\begin{tableorg}[!htbp]
\centering
\tablebodyfont
\setlength{\tabcolsep}{3pt}
\renewcommand{\arraystretch}{1.12}
\caption{Cleaning and composition of the training, validation and internal test splits. Left: pairs removed sequentially; parentheses indicate pairs edited without removal. Right: means per pair, except error-free pairs (\%). False findings (a), missing findings (b) and matched findings are split into normal and abnormal; these counts sum to each stated total before rounding. Targets are model-generated. The cleaned test split is descriptive only; all internal test results use the original 10,001 pairs.}\label{tab:dataset}
\begin{minipage}[t]{0.49\textwidth}
\vspace{0pt}
\begin{tabularx}{\linewidth}{@{}>{\raggedright\arraybackslash}Xrrr@{}}
\toprule
 & Train & Val. & Test \\
\midrule
\input{tables/supp_table5_cleaning.tex} 
\botrule
\end{tabularx}
\end{minipage}\hfill
\begin{minipage}[t]{0.47\textwidth}
\vspace{0pt}
\begin{tabularx}{\linewidth}{@{}>{\raggedright\arraybackslash}Xrrr@{}}
\toprule
 & Train & Val. & Test \\
\midrule
\input{tables/supp_table5_training_data.tex} 
\botrule
\end{tabularx}
\end{minipage}
\end{tableorg}

\begin{table}[!htbp]
\centering
\footnotesize
\setlength{\tabcolsep}{3pt}
\caption{Base models fine-tuned in this work, with their Hugging Face identifiers and per-model training configuration. The effective batch size (GPUs $\times$ micro-batch $\times$ gradient accumulation steps) was 2,048 for every model; all other settings were shared (Methods). Software: Axolotl 0.12.2, PyTorch 2.6, Transformers 4.53 and DeepSpeed 0.17 (ZeRO stage 3), with FlashAttention-2 and gradient checkpointing; NVIDIA H100 GPUs (94\,GB).}\label{tab:base_models}
\begin{tabular}{@{}lllllrrr@{}}
\toprule
Family & Model & Size & Domain & Hugging Face ID & GPUs & Micro-batch & Accum. \\
\midrule
\input{tables/supp_table6_base_models.tex} 
\botrule
\end{tabular}
\end{table}

\clearpage

\subsection*{Supplementary Figures}

\begin{figure}[!htbp]
\centering
\includegraphics[width=0.90\linewidth]{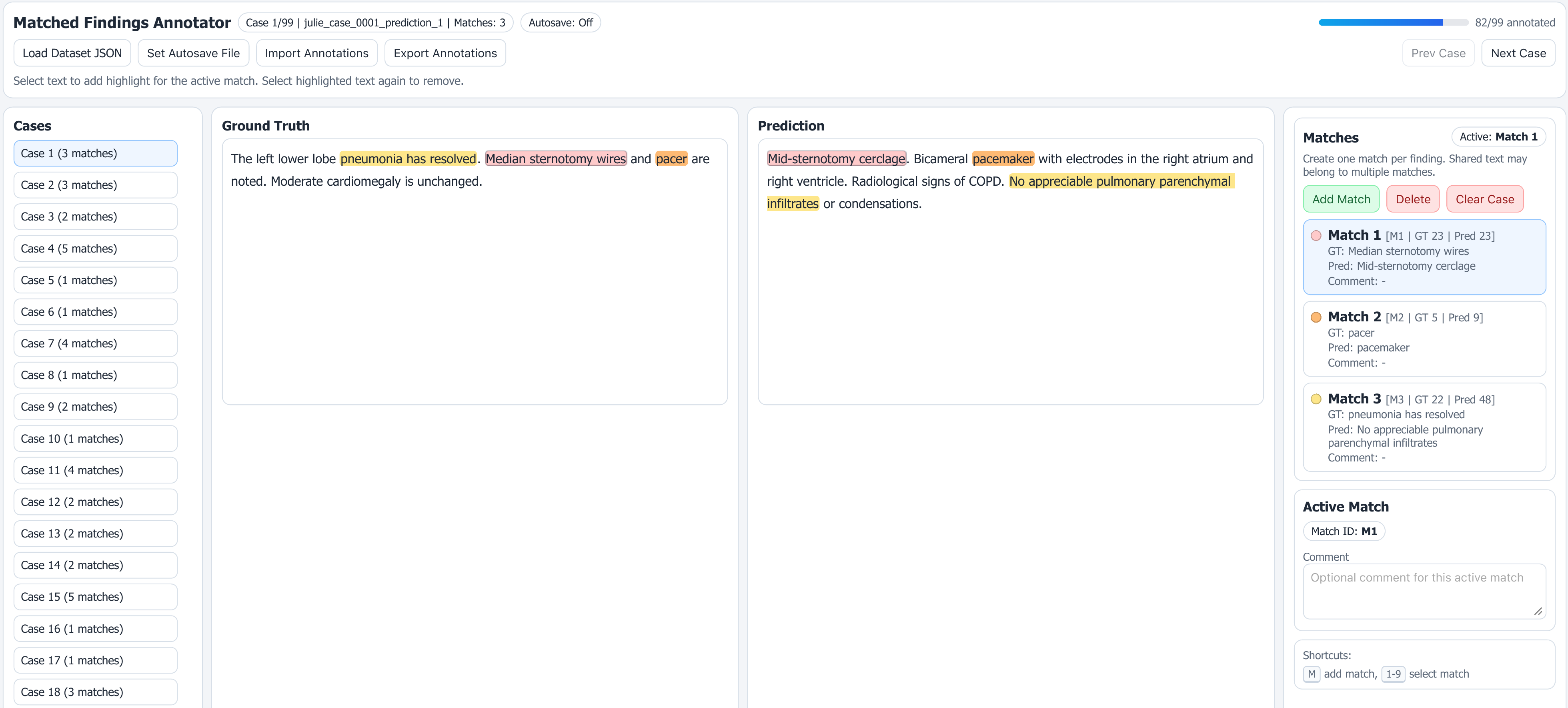}
\caption{RadEval-MF annotation tool, matching stage: the radiologist marks corresponding character spans in the reference (shown as ``Ground Truth'') and the candidate (``Prediction'') for each shared finding.}\label{sfig:ui1}
\end{figure}

\begin{figure}[!htbp]
\centering
\includegraphics[width=0.90\linewidth]{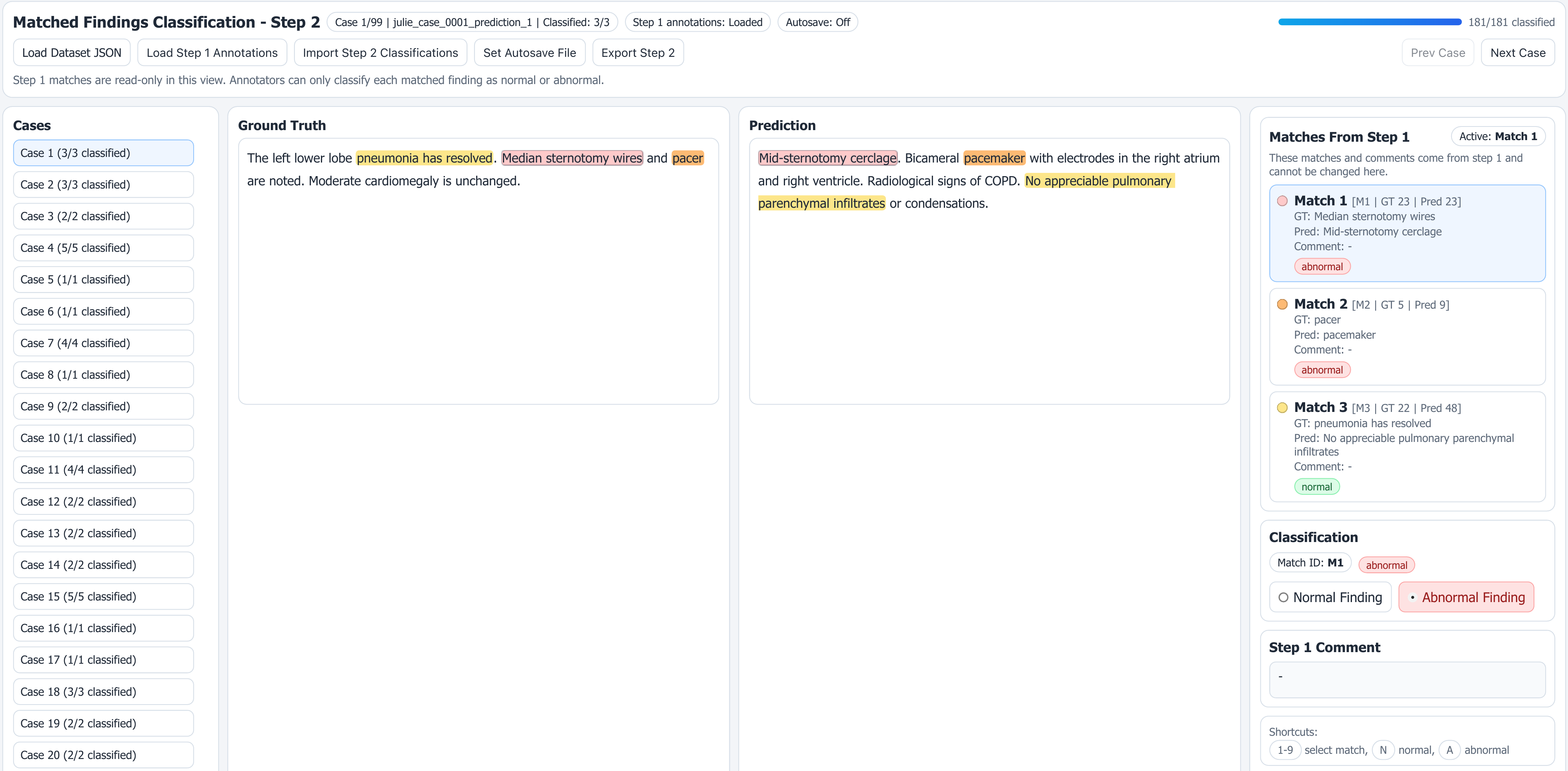}
\caption{RadEval-MF annotation tool, classification stage: each match is labelled normal or abnormal; its spans are shown but cannot be edited.}\label{sfig:ui2}
\end{figure}

\clearpage
\begin{figure}[!htbp]
\centering
\includegraphics[page=1,width=\linewidth]{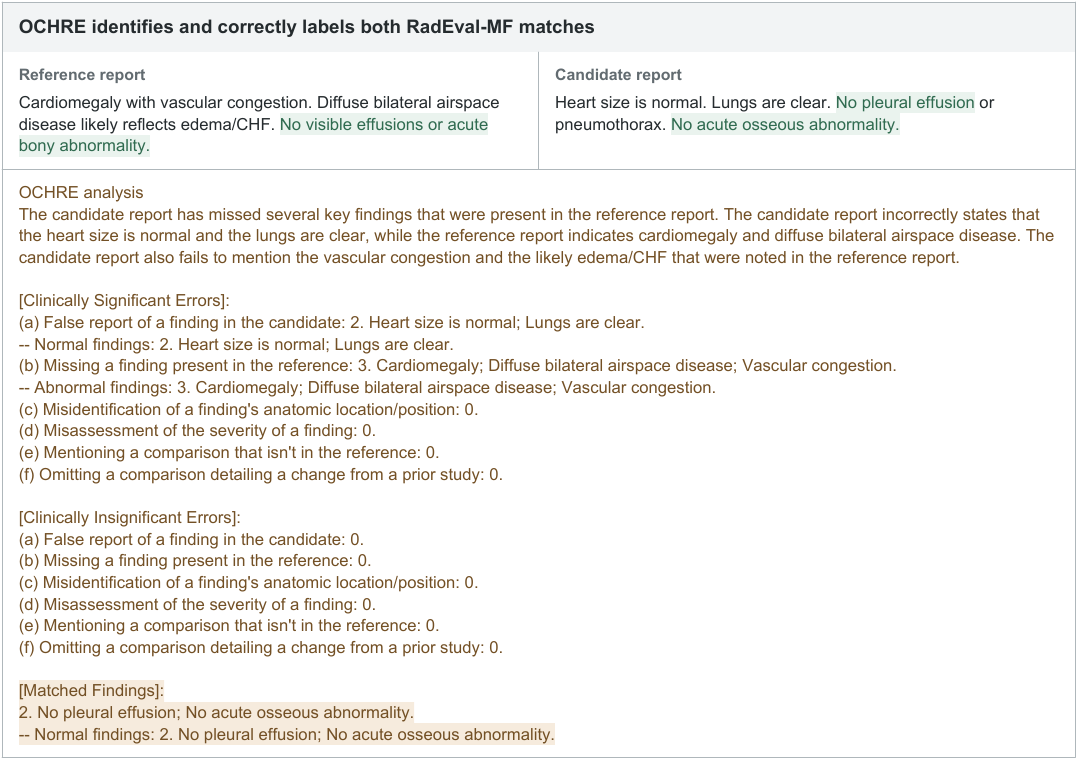}
\caption{Agreement with RadEval-MF matched-finding annotations. OCHRE correctly identifies and labels both normal matches. Reports and analyses are reproduced unchanged. Green/red report highlights show radiologist-annotated normal/abnormal matches from RadEval-MF; ochre highlights mark relevant OCHRE analysis passages.}\label{sfig:mf_agreement}
\end{figure}

\clearpage
\begin{figure}[!htbp]
\centering
\includegraphics[page=2,width=\linewidth]{figures/supp_radevalmf_examples.pdf}
\caption{Omission of a shared abnormal finding. Both reports describe persistent left basilar opacity, annotated as a match in RadEval-MF but absent from OCHRE's analysis. Reports and analyses are reproduced unchanged. Report highlights show RadEval-MF radiologist annotations; colours follow Supplementary Fig.~\ref{sfig:mf_agreement}.}\label{sfig:mf_omission}
\end{figure}

\clearpage
\begin{figure}[!htbp]
\centering
\includegraphics[page=3,width=\linewidth]{figures/supp_radevalmf_examples.pdf}
\caption{Recognition of a device discrepancy without a matched finding. OCHRE identifies the different lead counts but lists no pacemaker match, although the shared device is annotated in RadEval-MF. Reports and analyses are reproduced unchanged. Report highlights show RadEval-MF radiologist annotations; colours follow Supplementary Fig.~\ref{sfig:mf_agreement}.}\label{sfig:mf_attribute}
\end{figure}

\clearpage
\begin{figure}[!htbp]
\centering
\includegraphics[page=4,width=\linewidth]{figures/supp_radevalmf_examples.pdf}
\caption{Different grouping of matched findings. RadEval-MF records one combined normal match; OCHRE lists three items. One-to-one matching credits only one despite the shared content. Reports and analyses are reproduced unchanged. Report highlights show RadEval-MF radiologist annotations; colours follow Supplementary Fig.~\ref{sfig:mf_agreement}.}\label{sfig:mf_granularity}
\end{figure}

\clearpage
\subsection*{Supplementary Note 1: Prompt for normal/abnormal classification}\phantomsection\label{snote1}
The following prompt was issued to GPT-OSS-120B once per listed matched finding or significant (a)/(b) error to construct the OCHRE training targets.

\begin{promptbox}[prompt neutral]{GPT-OSS-120B classification prompt}
You are a board-certified radiologist assisting in the second stage of a radiology report evaluation process.\\[4pt]
Two reports, a reference report and a candidate report (generated by an AI system), have already been compared.\\[4pt]
\textbf{Reference report:} \{reference\_report\}\\
\textbf{Candidate report:} \{candidate\_report\}\\
\textbf{Finding:} \{finding\_sentence\}\\[4pt]
The finding has been identified during this comparison as type:\\
(\{finding\_type\}): \{finding\_type\_\allowbreak descriptions[\allowbreak finding\_type]\}\\[4pt]
Your task is to classify this finding as either a normal condition or an abnormal condition, based on the medical meaning in context.\\[4pt]
\textbf{Normal condition:} Includes normal anatomy, absence of disease, or explicitly normal statements (e.g., heart size within normal limits, no pleural effusion).\\[4pt]
\textbf{Abnormal condition:} Includes pathological findings (disease, trauma, abnormal changes) or the presence/position/status of medical devices and post-surgical changes (e.g., consolidation, pneumothorax, endotracheal tube, central line, sternotomy wires).\\[4pt]
If uncertain, decide based on whether the finding implies pathology or medical intervention (abnormal) versus a healthy/expected state (normal).\\[4pt]
\textbf{Answer only with:}\\
normal condition\\
abnormal condition
\end{promptbox}

\clearpage
\subsection*{Supplementary Note 2: OCHRE evaluation prompt}\phantomsection\label{snote2}
The evaluator prompt below matches the code wording and output format; spacing is adapted for display, and \{text1\} and \{text2\} denote the reference and candidate reports.

\begin{promptbox}[prompt neutral]{OCHRE prompt}
\textbf{Objective:} Evaluate the accuracy of a candidate radiology report in comparison to a reference radiology report composed by expert radiologists.\\[4pt]
\textbf{Process Overview:} You will be presented with:\\[2pt]
1. The criteria for making a judgment.\\
2. The reference radiology report.\\
3. The candidate radiology report.\\
4. The desired format for your assessment.\\[4pt]
\textbf{1. Criteria for Judgment:}\\[2pt]
For each candidate report, determine:\\[2pt]
The count of clinically significant errors.\\
The count of clinically insignificant errors.\\[2pt]
Errors can fall into one of these categories:\\[2pt]
a) False report of a finding in the candidate.\\
b) Missing a finding present in the reference.\\
c) Misidentification of a finding's anatomic location/position.\\
d) Misassessment of the severity of a finding.\\
e) Mentioning a comparison that isn't in the reference.\\
f) Omitting a comparison detailing a change from a prior study.\\
Note: Concentrate on the clinical findings rather than the report's writing style. Evaluate only the findings that appear in both reports.\\[4pt]
\textbf{2. Reference Report:}\\
\{text1\}\\[4pt]
\textbf{3. Candidate Report:}\\
\{text2\}\\[4pt]
\textbf{4. Reporting Your Assessment:}\\[2pt]
Follow this specific format for your output, even if no errors are found:
\par\vspace{3pt}\noindent{\color{promptborder}\rule{\linewidth}{0.35pt}}\par\vspace{3pt}\noindent
\texttt{\char96\char96\char96}\\\relax
\textbf{[Explanation]:}\\
<Explanation>\\[2pt]
\textbf{[Clinically Significant Errors]:}\\
(a) <Error Type>: <The number of errors>. <Error 1>; <Error 2>; ...; <Error n>\\
{-}{-} Normal findings: <The number of findings>. <Finding 1>; <Finding 2>; ...; <Finding n>\\
{-}{-} Abnormal findings: <The number of findings>. <Finding 1>; <Finding 2>; ...; <Finding n>\\
(b) <Error Type>: <The number of errors>. <Error 1>; <Error 2>; ...; <Error n>\\
{-}{-} Normal findings: <The number of findings>. <Finding 1>; <Finding 2>; ...; <Finding n>\\
{-}{-} Abnormal findings: <The number of findings>. <Finding 1>; <Finding 2>; ...; <Finding n>\\
(c) <Error Type>: <The number of errors>. <Error 1>; <Error 2>; ...; <Error n>\\
...\\
(f) <Error Type>: <The number of errors>. <Error 1>; <Error 2>; ...; <Error n>\\[2pt]
\textbf{[Clinically Insignificant Errors]:}\\
(a) <Error Type>: <The number of errors>. <Error 1>; <Error 2>; ...; <Error n>\\
...\\
(f) <Error Type>: <The number of errors>. <Error 1>; <Error 2>; ...; <Error n>\\[2pt]
\textbf{[Matched Findings]:}\\
<The number of matched findings>. <Finding 1>; <Finding 2>; ...; <Finding n>\\
{-}{-} Normal findings: <The number of findings>. <Finding 1>; <Finding 2>; ...; <Finding n>\\
{-}{-} Abnormal findings: <The number of findings>. <Finding 1>; <Finding 2>; ...; <Finding n>\\
\texttt{\char96\char96\char96}
\end{promptbox}

\clearpage
\subsection*{Supplementary Note 3: Example training target}\phantomsection\label{snote3}
Example from the cleaned training set: a GPT-4 GREEN analysis with normal and abnormal labels from GPT-OSS-120B, illustrating the training-target format.

\textbf{Reference report:} ``1. The patient just had sternotomy for CABG. 2. There is no pneumothorax or pleural effusion. 3. Moderate cardiomegaly is unchanged.''

\textbf{Candidate report:} ``Moderate pulmonary edema is new, with increased small bilateral pleural effusion and compressive atelectasis. The patient has prior sternotomy for CABG. Mild cardiomegaly is unchanged. There is no pneumothorax.''

\begin{promptbox}[prompt neutral]{OCHRE response}
\textbf{[Explanation]:}\\
The candidate report has several discrepancies when compared to the reference report. It falsely reports the presence of pulmonary edema, bilateral pleural effusion, and compressive atelectasis. It also misassesses the severity of cardiomegaly, describing it as mild instead of moderate as in the reference report.\\[4pt]
\textbf{[Clinically Significant Errors]:}\\
(a) False report of a finding in the candidate: 3. Pulmonary edema; Bilateral pleural effusion; Compressive atelectasis.\\
-- \textcolor{abn}{\textbf{Abnormal findings:}} 3. Pulmonary edema; Bilateral pleural effusion; Compressive atelectasis.\\
(d) Misassessment of the severity of a finding: 1. Cardiomegaly.\\[4pt]
\textbf{[Clinically Insignificant Errors]:}\\
None.\\[4pt]
\textbf{[Matched Findings]:}\\
2. The patient had sternotomy for CABG; There is no pneumothorax.\\
-- \textcolor{nrm}{\textbf{Normal findings:}} 1. There is no pneumothorax.\\
-- \textcolor{abn}{\textbf{Abnormal findings:}} 1. The patient had sternotomy for CABG
\end{promptbox}

\end{document}

%% file: tables/numbers.tex
\newcommand{\nTrainPairs}{1{,}486}        
\newcommand{\wStar}{0.75}              
\newcommand{\tauTrainWstar}{0.48}      
\newcommand{\tauTrainEqual}{0.45}      
\newcommand{\tauTrainFPzero}{0.45}     
\newcommand{\tauTrainFNzero}{0.40}     
\newcommand{\tauTestFNzero}{0.37}      
\newcommand{\tauTrainAttrFour}{0.44}   

%% file: tables/table2_preferences.tex
\multicolumn{5}{@{}l}{\textit{General NLP and clinically specialised metrics}} \\
BLEU & \ci{0.53}{0.45}{0.61} & \ci{0.44}{0.33}{0.55} & \ci{0.28}{0.20}{0.35} & 11.7 \\
ROUGE & \ci{\underline{0.69}}{0.58}{0.81} & \ci{0.47}{0.36}{0.56} & \ci{0.40}{0.33}{0.46} & 5.7 \\
BERTScore & \ci{0.60}{0.46}{0.73} & \ci{0.47}{0.36}{0.57} & \ci{\underline{0.47}}{0.41}{0.53} & 7.5 \\
CheXbert & \ci{0.54}{0.43}{0.63} & \ci{0.53}{0.41}{0.62} & \ci{0.20}{0.13}{0.28} & 10.0 \\
RadGraph & \ci{0.60}{0.48}{0.72} & \ci{0.45}{0.33}{0.56} & \ci{0.35}{0.28}{0.43} & 9.2 \\
RadCliQ-v1 & \ci{0.61}{0.46}{0.74} & \ci{0.55}{0.45}{0.63} & \ci{\textbf{0.49}}{0.42}{0.55} & \underline{4.0} \\
RaTEScore & \ci{0.61}{0.48}{0.73} & \ci{0.53}{0.41}{0.62} & \ci{0.46}{0.39}{0.52} & 5.3 \\
SRRBert & \ci{0.57}{0.44}{0.69} & \ci{0.52}{0.39}{0.62} & \ci{0.21}{0.12}{0.29} & 10.0 \\
RadEval BERTScore & \ci{0.61}{0.46}{0.74} & \ci{0.50}{0.39}{0.60} & \ci{0.30}{0.23}{0.38} & 7.7 \\
CREPE & \ci{0.62}{0.49}{0.75} & \ci{0.51}{0.42}{0.59} & \ci{0.28}{0.20}{0.36} & 7.2 \\
\midrule
\multicolumn{5}{@{}l}{\textit{Generative LLM-based metrics}} \\
GREEN & \ci{0.62}{0.50}{0.74} & \ci{0.59}{0.51}{0.67} & \ci{0.39}{0.32}{0.47} & 4.2 \\
CRIMSON & \ci{0.59}{0.45}{0.70} & \ci{\textbf{0.66}}{0.59}{0.74} & \ci{0.25}{0.18}{0.32} & 7.3 \\
\midrule
\multicolumn{5}{@{}l}{\textit{OCHRE (ours)}} \\
OCHRE & \ci{\textbf{0.70}}{0.59}{0.81} & \ci{\underline{0.65}}{0.57}{0.72} & \ci{\textbf{0.49}}{0.43}{0.55} & \textbf{1.3} \\
\multicolumn{5}{@{}l}{\grey{\textit{Ablations (not ranked)}}} \\
{\settowidth{\dimen0}{RadEval BERTScore}\resizebox{\dimen0}{!}{\grey{OCHRE, GREEN scoring}}} & \grey{\ci{0.66}{0.55}{0.78}} & \grey{\ci{0.61}{0.53}{0.68}} & \grey{\ci{0.49}{0.43}{0.55}} & \grey{--} \\
\grey{Qwen-3 4B} & \grey{\ci{0.65}{0.53}{0.77}} & \grey{\ci{0.61}{0.53}{0.69}} & \grey{\ci{0.46}{0.40}{0.52}} & \grey{--} \\
\grey{Qwen-3 1.7B} & \grey{\ci{0.61}{0.48}{0.72}} & \grey{\ci{0.64}{0.56}{0.72}} & \grey{\ci{0.52}{0.46}{0.57}} & \grey{--} \\

%% file: tables/table3_error_counts.tex
\multicolumn{8}{@{}l}{\textit{ReXVal}} \\
GREEN                    & \pmsd{0.84}{0.99} & 0.70 & 0.61 & 0.82 & 0.81 & 0.92 & 0.92 \\
OCHRE (ours)                & \pmsd{0.88}{1.00} & 0.69 & 0.62 & 0.88 & 0.81 & 0.90 & 0.93 \\
\multicolumn{8}{@{}l}{\grey{\textit{Ablations (not ranked)}}} \\
\grey{Qwen-3 4B}         & \grey{\pmsd{0.85}{0.94}} & \grey{0.72} & \grey{0.62} & \grey{0.84} & \grey{0.84} & \grey{0.90} & \grey{0.92} \\
\grey{Qwen-3 1.7B}       & \grey{\pmsd{0.90}{1.01}} & \grey{0.71} & \grey{0.59} & \grey{0.81} & \grey{0.85} & \grey{0.89} & \grey{0.92} \\
\midrule
\multicolumn{8}{@{}l}{\textit{RadEval}} \\
GREEN                    & \pmsd{1.96}{1.67} & 0.37 & 0.38 & 0.78 & 0.79 & 0.82 & 0.69 \\
OCHRE (ours)                & \pmsd{1.56}{1.43} & 0.60 & 0.44 & 0.77 & 0.79 & 0.82 & 0.69 \\
\multicolumn{8}{@{}l}{\grey{\textit{Ablations (not ranked)}}} \\
\grey{Qwen-3 4B}         & \grey{\pmsd{1.57}{1.41}} & \grey{0.59} & \grey{0.42} & \grey{0.78} & \grey{0.80} & \grey{0.83} & \grey{0.68} \\
\grey{Qwen-3 1.7B}       & \grey{\pmsd{1.52}{1.42}} & \grey{0.62} & \grey{0.45} & \grey{0.77} & \grey{0.79} & \grey{0.83} & \grey{0.68} \\

%% file: tables/table4_kendall_tau.tex
\multicolumn{7}{@{}l}{\textit{General NLP and clinically specialised metrics}} \\
BLEU & \ci{0.32}{0.17}{0.45} & \ci{0.00}{\textminus{}0.06}{0.08} & \ci{0.16}{0.08}{0.25} & \ci{\phantom{\textminus}0.19}{\phantom{\textminus}0.07}{\phantom{\textminus}0.30} & \ci{0.10}{\textminus{}0.03}{0.24} & \ci{\phantom{\textminus}0.18}{\phantom{\textminus}0.04}{\phantom{\textminus}0.30} \\
ROUGE & \ci{0.55}{0.42}{0.65} & \ci{0.03}{\textminus{}0.04}{0.09} & \ci{0.21}{0.15}{0.28} & \ci{\phantom{\textminus}0.38}{\phantom{\textminus}0.31}{\phantom{\textminus}0.46} & \ci{0.18}{\phantom{\textminus}0.08}{0.27} & \ci{\phantom{\textminus}0.31}{\phantom{\textminus}0.20}{\phantom{\textminus}0.39} \\
BERTScore & \ci{0.49}{0.35}{0.59} & \ci{0.01}{\textminus{}0.06}{0.09} & \ci{0.28}{0.21}{0.35} & \ci{\phantom{\textminus}0.42}{\phantom{\textminus}0.35}{\phantom{\textminus}0.50} & \ci{0.25}{\phantom{\textminus}0.15}{0.34} & \ci{\phantom{\textminus}0.28}{\phantom{\textminus}0.19}{\phantom{\textminus}0.37} \\
CheXbert & \ci{0.41}{0.27}{0.53} & \ci{0.35}{\phantom{\textminus}0.28}{0.42} & \ci{0.20}{0.12}{0.27} & \ci{\phantom{\textminus}0.15}{\phantom{\textminus}0.04}{\phantom{\textminus}0.26} & \ci{0.24}{\phantom{\textminus}0.13}{0.34} & \ci{\textminus{}0.05}{\textminus{}0.17}{\phantom{\textminus}0.07} \\
RadGraph & \ci{0.55}{0.42}{0.65} & \ci{0.01}{\textminus{}0.06}{0.08} & \ci{0.34}{0.27}{0.40} & \ci{\phantom{\textminus}0.39}{\phantom{\textminus}0.29}{\phantom{\textminus}0.48} & \ci{0.24}{\phantom{\textminus}0.13}{0.34} & \ci{\phantom{\textminus}0.24}{\phantom{\textminus}0.13}{\phantom{\textminus}0.33} \\
RadCliQ-v1 & \ci{0.63}{0.55}{0.70} & \ci{0.12}{\phantom{\textminus}0.05}{0.18} & \ci{0.32}{0.26}{0.38} & \ci{\phantom{\textminus}0.45}{\phantom{\textminus}0.37}{\phantom{\textminus}0.52} & \ci{0.23}{\phantom{\textminus}0.13}{0.33} & \ci{\phantom{\textminus}0.29}{\phantom{\textminus}0.20}{\phantom{\textminus}0.39} \\
RaTEScore & \ci{0.51}{0.36}{0.61} & \ci{0.05}{\textminus{}0.02}{0.12} & \ci{0.35}{0.29}{0.41} & \ci{\phantom{\textminus}0.45}{\phantom{\textminus}0.37}{\phantom{\textminus}0.52} & \ci{0.26}{\phantom{\textminus}0.16}{0.36} & \ci{\phantom{\textminus}0.28}{\phantom{\textminus}0.18}{\phantom{\textminus}0.37} \\
SRRBert & \ci{0.46}{0.31}{0.58} & \ci{0.17}{\phantom{\textminus}0.10}{0.25} & \ci{0.10}{0.03}{0.18} & \ci{\phantom{\textminus}0.24}{\phantom{\textminus}0.13}{\phantom{\textminus}0.34} & \ci{0.17}{\phantom{\textminus}0.05}{0.27} & \ci{\phantom{\textminus}0.13}{\phantom{\textminus}0.02}{\phantom{\textminus}0.24} \\
RadEval BERTScore & \ci{0.54}{0.43}{0.63} & \ci{0.04}{\textminus{}0.02}{0.10} & \ci{0.21}{0.15}{0.27} & \ci{\phantom{\textminus}0.31}{\phantom{\textminus}0.21}{\phantom{\textminus}0.39} & \ci{0.09}{\textminus{}0.02}{0.19} & \ci{\phantom{\textminus}0.27}{\phantom{\textminus}0.17}{\phantom{\textminus}0.37} \\
CREPE & \ci{\textbf{0.74}}{0.67}{0.79} & \ci{0.50}{\phantom{\textminus}0.44}{0.55} & \ci{0.27}{0.20}{0.34} & \ci{\textminus{}0.20}{\textminus{}0.28}{\textminus{}0.11} & \ci{0.07}{\textminus{}0.03}{0.17} & \ci{\textminus{}0.37}{\textminus{}0.44}{\textminus{}0.28} \\
\midrule
\multicolumn{7}{@{}l}{\textit{Generative LLM-based metrics}} \\
GREEN & \ci{0.64}{0.52}{0.74} & \ci{0.19}{\phantom{\textminus}0.11}{0.27} & \ci{\underline{0.37}}{0.31}{0.43} & \ci{\phantom{\textminus}0.55}{\phantom{\textminus}0.46}{\phantom{\textminus}0.62} & \ci{\underline{0.42}}{\phantom{\textminus}0.32}{0.51} & \ci{\phantom{\textminus}0.24}{\phantom{\textminus}0.12}{\phantom{\textminus}0.34} \\
GREEN EC & \ci{\textbf{0.74}}{0.66}{0.82} & \ci{0.44}{\phantom{\textminus}0.38}{0.50} & \ci{0.25}{0.18}{0.32} & -- & -- & -- \\
GREEN MF & -- & -- & -- & \ci{\phantom{\textminus}\textbf{0.65}}{\phantom{\textminus}0.58}{\phantom{\textminus}0.71} & -- & -- \\
CRIMSON & \ci{0.61}{0.49}{0.70} & \ci{0.25}{\phantom{\textminus}0.17}{0.33} & \ci{0.26}{0.19}{0.32} & \ci{\phantom{\textminus}0.34}{\phantom{\textminus}0.25}{\phantom{\textminus}0.42} & \ci{0.21}{\phantom{\textminus}0.11}{0.31} & \ci{\phantom{\textminus}0.19}{\phantom{\textminus}0.07}{\phantom{\textminus}0.31} \\
CRIMSON EC & \ci{\textbf{0.74}}{0.66}{0.81} & \ci{\textbf{0.56}}{\phantom{\textminus}0.50}{0.62} & \ci{0.18}{0.10}{0.26} & -- & -- & -- \\
CRIMSON MF & -- & -- & -- & -- & -- & \ci{\phantom{\textminus}\textbf{0.81}}{\phantom{\textminus}0.75}{\phantom{\textminus}0.86} \\
\midrule
\multicolumn{7}{@{}l}{\textit{OCHRE (ours)}} \\
OCHRE & \ci{0.65}{0.54}{0.74} & \ci{0.15}{\phantom{\textminus}0.06}{0.22} & \ci{\textbf{0.38}}{0.31}{0.44} & \ci{\phantom{\textminus}0.48}{\phantom{\textminus}0.41}{\phantom{\textminus}0.56} & \ci{0.28}{\phantom{\textminus}0.17}{0.38} & \ci{\phantom{\textminus}0.29}{\phantom{\textminus}0.18}{\phantom{\textminus}0.39} \\
OCHRE EC & \ci{\underline{0.73}}{0.63}{0.81} & \ci{\underline{0.54}}{\phantom{\textminus}0.48}{0.60} & \ci{0.25}{0.17}{0.32} & -- & -- & -- \\
OCHRE MF & -- & -- & -- & \ci{\phantom{\textminus}\underline{0.62}}{\phantom{\textminus}0.54}{\phantom{\textminus}0.69} & \ci{\textbf{0.69}}{\phantom{\textminus}0.61}{0.77} & \ci{\phantom{\textminus}\underline{0.64}}{\phantom{\textminus}0.55}{\phantom{\textminus}0.73} \\
\multicolumn{7}{@{}l}{\grey{\textit{Ablations (not ranked)}}} \\
\grey{Qwen-3 4B} & \grey{\ci{0.63}{0.52}{0.72}} & \grey{\ci{0.15}{\phantom{\textminus}0.06}{0.23}} & \grey{\ci{0.36}{0.30}{0.43}} & \grey{\ci{\phantom{\textminus}0.52}{\phantom{\textminus}0.43}{\phantom{\textminus}0.60}} & \grey{\ci{0.31}{\phantom{\textminus}0.20}{0.41}} & \grey{\ci{\phantom{\textminus}0.32}{\phantom{\textminus}0.21}{\phantom{\textminus}0.43}} \\
\grey{Qwen-3 4B EC} & \grey{\ci{0.74}{0.65}{0.81}} & \grey{\ci{0.53}{\phantom{\textminus}0.47}{0.58}} & \grey{\ci{0.25}{0.17}{0.32}} & \grey{--} & \grey{--} & \grey{--} \\
\grey{Qwen-3 4B MF} & \grey{--} & \grey{--} & \grey{--} & \grey{\ci{\phantom{\textminus}0.64}{\phantom{\textminus}0.57}{\phantom{\textminus}0.70}} & \grey{\ci{0.68}{\phantom{\textminus}0.59}{0.75}} & \grey{\ci{\phantom{\textminus}0.67}{\phantom{\textminus}0.58}{\phantom{\textminus}0.75}} \\
\grey{Qwen-3 1.7B} & \grey{\ci{0.65}{0.55}{0.73}} & \grey{\ci{0.15}{\phantom{\textminus}0.07}{0.23}} & \grey{\ci{0.40}{0.33}{0.46}} & \grey{\ci{\phantom{\textminus}0.54}{\phantom{\textminus}0.46}{\phantom{\textminus}0.60}} & \grey{\ci{0.28}{\phantom{\textminus}0.17}{0.38}} & \grey{\ci{\phantom{\textminus}0.36}{\phantom{\textminus}0.26}{\phantom{\textminus}0.46}} \\
\grey{Qwen-3 1.7B EC} & \grey{\ci{0.74}{0.67}{0.80}} & \grey{\ci{0.55}{\phantom{\textminus}0.49}{0.60}} & \grey{\ci{0.22}{0.15}{0.30}} & \grey{--} & \grey{--} & \grey{--} \\
\grey{Qwen-3 1.7B MF} & \grey{--} & \grey{--} & \grey{--} & \grey{\ci{\phantom{\textminus}0.66}{\phantom{\textminus}0.59}{\phantom{\textminus}0.72}} & \grey{\ci{0.68}{\phantom{\textminus}0.59}{0.75}} & \grey{\ci{\phantom{\textminus}0.73}{\phantom{\textminus}0.66}{\phantom{\textminus}0.79}} \\

%% file: tables/table5_radevalmf_agreement.tex
GREEN & \pmsd{0.68}{0.75} & 0.47 & NA & NA & NA & NA & \ci{0.67}{0.63}{0.71} & NA & NA \\
\midrule
OCHRE (ours) & \pmsd{0.68}{0.72} & 0.46 & \pmsd{0.35}{0.59} & 0.71 & \pmsd{0.43}{0.60} & 0.63 & \ci{0.67}{0.63}{0.71} & 0.97 & \ci{0.65}{0.61}{0.70} \\
\multicolumn{10}{@{}l}{\grey{\textit{Ablations (not ranked)}}} \\
\grey{Qwen-3 4B} & \grey{\pmsd{0.70}{0.73}} & \grey{0.46} & \grey{\pmsd{0.38}{0.62}} & \grey{0.69} & \grey{\pmsd{0.40}{0.61}} & \grey{0.67} & \grey{\ci{0.69}{0.64}{0.72}} & \grey{0.97} & \grey{\ci{0.66}{0.62}{0.70}} \\
\grey{Qwen-3 1.7B} & \grey{\pmsd{0.64}{0.71}} & \grey{0.49} & \grey{\pmsd{0.35}{0.61}} & \grey{0.72} & \grey{\pmsd{0.37}{0.55}} & \grey{0.66} & \grey{\ci{0.70}{0.66}{0.74}} & \grey{0.96} & \grey{\ci{0.68}{0.64}{0.71}} \\

%% file: tables/main_computing_cost.tex
Parameters & 6.7B & 1.7B & 4.0B & 8.2B \\
\midrule
\multicolumn{5}{@{}l}{\textit{Training}} \\
GPUs & -- & 2 & 4 & 4 \\
GPU hours & -- & 22.7 & 48.1 & 72.7 \\
CO$_2$-eq.\ (kg) & -- & 4.7 & 9.5 & 14.3 \\
\midrule
\multicolumn{5}{@{}l}{\textit{Agreement with radiologists}} \\
GreenPref (accuracy) $\uparrow$ & 0.62 & 0.61 & 0.65 & 0.70 \\
RadPref ($\tau_\Delta$) $\uparrow$ & 0.59 & 0.64 & 0.61 & 0.65 \\
RaTE2 ($\tau$) $\uparrow$ & 0.39 & 0.52 & 0.46 & 0.49 \\
\midrule
\multicolumn{5}{@{}l}{\textit{Inference per report pair}} \\
Time (s) & 5.96 (1.33) & 6.29 (1.28) & 7.92 (1.56) & 8.33 (1.67) \\
Cost (USD per 1,000) & 21.6 (4.8) & 22.8 (4.7) & 28.7 (5.7) & 30.2 (6.0) \\
CO$_2$-eq.\ (g per 1,000) & 168 (48) & 111 (32) & 177 (58) & 200 (59) \\

%% file: tables/table7_radevalmf_composition_a.tex
Report pairs            & 148 & 60 & 208 \\
Matched findings        & 267 & 57 & 324 \\
\quad Normal            & 143 & 13 & 156 \\
\quad Abnormal          & 124 & 44 & 168 \\
Matches per pair (mean) & 1.80 & 0.95 & 1.56 \\

%% file: tables/table7_radevalmf_composition_b.tex
Pairs per radiologist (1 / 2)                     & 99 / 109 \\
Pairs with / without matched findings        & 158 / 50 \\
Multi-span matched findings (ref. / cand.)   & 41 / 39 \\
Words per matched finding (mean)             & 6.1 \\
Words per report (median; ref. / cand.)      & 36.5 / 29.5 \\

%% file: tables/supp_table1_weighting.tex
\multicolumn{5}{@{}l}{\rlap{\textit{Experiment 1: credit for matched findings (abnormal $2w$, normal $2(1-w)$)}}} \\
$w=0.00$ & \ci{0.34}{0.31}{0.39} & \ci{0.58}{0.48}{0.67} & \ci{0.51}{0.39}{0.60} & \ci{0.37}{0.30}{0.44} \\
$w=0.05$ & \ci{0.38}{0.34}{0.42} & \ci{0.68}{0.57}{0.80} & \ci{0.56}{0.45}{0.64} & \ci{0.39}{0.32}{0.46} \\
$w=0.10$ & \ci{0.38}{0.34}{0.42} & \ci{0.68}{0.57}{0.80} & \ci{0.57}{0.47}{0.65} & \ci{0.40}{0.32}{0.46} \\
$w=0.15$ & \ci{0.39}{0.35}{0.43} & \ci{0.68}{0.57}{0.80} & \ci{0.58}{0.49}{0.66} & \ci{0.40}{0.33}{0.47} \\
$w=0.20$ & \ci{0.39}{0.36}{0.43} & \ci{0.68}{0.57}{0.80} & \ci{0.59}{0.50}{0.67} & \ci{0.41}{0.34}{0.48} \\
$w=0.25$ & \ci{0.40}{0.37}{0.44} & \ci{0.68}{0.57}{0.80} & \ci{0.60}{0.51}{0.67} & \ci{0.42}{0.35}{0.49} \\
$w=0.30$ & \ci{0.41}{0.37}{0.45} & \ci{0.68}{0.57}{0.80} & \ci{0.60}{0.52}{0.68} & \ci{0.43}{0.36}{0.49} \\
$w=0.35$ & \ci{0.42}{0.39}{0.46} & \ci{0.68}{0.57}{0.80} & \ci{0.61}{0.53}{0.69} & \ci{0.44}{0.38}{0.51} \\
$w=0.40$ & \ci{0.43}{0.40}{0.47} & \ci{0.68}{0.57}{0.80} & \ci{0.62}{0.54}{0.69} & \ci{0.45}{0.39}{0.51} \\
$w=0.45$ & \ci{0.44}{0.41}{0.48} & \ci{0.68}{0.57}{0.80} & \ci{0.62}{0.54}{0.69} & \ci{0.46}{0.39}{0.52} \\
$w=0.50$ (equal credit) & \ci{0.45}{0.42}{0.49} & \ci{0.69}{0.59}{0.80} & \ci{0.63}{0.55}{0.70} & \ci{0.47}{0.41}{0.53} \\
$w=0.55$ & \ci{0.46}{0.43}{0.50} & \ci{0.70}{0.60}{0.81} & \ci{0.63}{0.55}{0.70} & \ci{0.48}{0.42}{0.53} \\
$w=0.60$ & \ci{0.47}{0.44}{0.51} & \ci{0.70}{0.60}{0.81} & \ci{0.64}{0.56}{0.71} & \ci{0.49}{0.43}{0.54} \\
$w=0.65$ & \ci{0.47}{0.44}{0.51} & \ci{0.70}{0.60}{0.81} & \ci{0.64}{0.57}{0.71} & \ci{0.49}{0.43}{0.54} \\
$w=0.70$ & \ci{0.48}{0.45}{0.51} & \ci{0.70}{0.59}{0.81} & \ci{0.65}{0.57}{0.72} & \ci{0.49}{0.43}{0.55} \\
$w=0.75$ (calibrated) & \ci{0.48}{0.45}{0.52} & \ci{0.70}{0.59}{0.81} & \ci{0.65}{0.57}{0.72} & \ci{0.49}{0.43}{0.55} \\
$w=0.80$ & \ci{0.48}{0.45}{0.51} & \ci{0.70}{0.59}{0.81} & \ci{0.65}{0.57}{0.72} & \ci{0.49}{0.43}{0.54} \\
$w=0.85$ & \ci{0.47}{0.44}{0.50} & \ci{0.70}{0.59}{0.81} & \ci{0.66}{0.59}{0.73} & \ci{0.47}{0.41}{0.53} \\
$w=0.90$ & \ci{0.45}{0.42}{0.48} & \ci{0.70}{0.59}{0.81} & \ci{0.66}{0.59}{0.73} & \ci{0.45}{0.39}{0.51} \\
$w=0.95$ & \ci{0.43}{0.40}{0.46} & \ci{0.70}{0.59}{0.81} & \ci{0.67}{0.60}{0.73} & \ci{0.42}{0.35}{0.48} \\
$w=1.00$ & \ci{0.25}{0.20}{0.30} & \ci{0.67}{0.59}{0.76} & \ci{0.63}{0.54}{0.71} & \ci{0.25}{0.16}{0.33} \\
\midrule
\multicolumn{5}{@{}l}{\rlap{\textit{Experiment 2: one error weight changed at $w=0.75$ (others 1)}}} \\
All error weights 1 (calibrated)    & \ci{0.48}{0.45}{0.52} & \ci{0.70}{0.59}{0.81} & \ci{0.65}{0.57}{0.72} & \ci{0.49}{0.43}{0.55} \\
$\alpha_{\mathrm{FP}}=0$            & \ci{0.45}{0.41}{0.48} & \ci{0.65}{0.54}{0.77} & \ci{0.60}{0.52}{0.67} & \ci{0.46}{0.40}{0.52} \\
$\alpha_{\mathrm{FP}}=2$            & \ci{0.48}{0.45}{0.51} & \ci{0.70}{0.59}{0.81} & \ci{0.65}{0.57}{0.72} & \ci{0.48}{0.42}{0.54} \\
$\alpha_{\mathrm{FN}}=0$            & \ci{0.40}{0.36}{0.43} & \ci{0.72}{0.62}{0.82} & \ci{0.46}{0.36}{0.55} & \ci{0.37}{0.31}{0.43} \\
$\alpha_{\mathrm{FN}}=2$            & \ci{0.48}{0.45}{0.52} & \ci{0.68}{0.57}{0.80} & \ci{0.66}{0.58}{0.72} & \ci{0.49}{0.43}{0.55} \\
$\gamma=0$                          & \ci{0.49}{0.46}{0.52} & \ci{0.69}{0.58}{0.80} & \ci{0.65}{0.59}{0.72} & \ci{0.50}{0.43}{0.56} \\
$\gamma=4$                          & \ci{0.44}{0.40}{0.47} & \ci{0.65}{0.54}{0.77} & \ci{0.62}{0.53}{0.70} & \ci{0.44}{0.39}{0.50} \\
$\delta=0$                          & \ci{0.48}{0.45}{0.52} & \ci{0.69}{0.58}{0.80} & \ci{0.64}{0.57}{0.71} & \ci{0.49}{0.44}{0.55} \\
$\delta=4$                          & \ci{0.47}{0.44}{0.50} & \ci{0.71}{0.60}{0.82} & \ci{0.66}{0.58}{0.73} & \ci{0.47}{0.41}{0.53} \\

%% file: tables/supp_table7_task2_by_modality.tex
All & 370 & \ci{0.39}{0.32}{0.47} & \ci{\textbf{0.49}}{0.43}{0.55} \\
\midrule
CT & 126 & \ci{0.32}{0.17}{0.45} & \ci{\textbf{0.51}}{0.42}{0.59} \\
MRI & 125 & \ci{0.35}{0.22}{0.48} & \ci{\textbf{0.52}}{0.41}{0.61} \\
Ultrasound & 76 & \ci{\textbf{0.43}}{0.27}{0.58} & \ci{0.41}{0.25}{0.55} \\
X-ray & 43 & \ci{\textbf{0.61}}{0.44}{0.76} & \ci{0.50}{0.26}{0.68} \\

%% file: tables/supp_table2_internal_mae.tex
\multicolumn{10}{@{}l}{\textit{Original GREEN}} \\
GREEN                & 0.69 & NA / NA & NA / NA & 0.12 & 0.14 & 0.10 & 0.08 & 0.29 & NA / NA \\
\midrule
\multicolumn{10}{@{}l}{\textit{Fine-tuned models: OCHRE (ours)}} \\
Gemma-3 270M         & 1.00 & 0.24 / 0.42 & 0.26 / 0.41 & 0.18 & 0.20 & 0.12 & 0.09 & 0.43 & 0.37 / 0.33 \\
Gemma-3 1B           & 0.76 & 0.19 / 0.31 & 0.19 / 0.28 & 0.13 & 0.15 & 0.10 & 0.08 & 0.30 & 0.25 / 0.22 \\
Gemma-3 4B           & 0.68 & 0.17 / 0.27 & 0.17 / 0.24 & 0.11 & 0.14 & 0.10 & 0.07 & 0.25 & 0.22 / 0.19 \\
MedGemma 4B          & 0.71 & 0.20 / 0.28 & 0.18 / 0.25 & 0.11 & 0.13 & 0.09 & 0.08 & 0.26 & 0.22 / 0.19 \\
LFM2 350M            & 0.95 & 0.24 / 0.42 & 0.25 / 0.39 & 0.16 & 0.17 & 0.13 & 0.09 & 0.41 & 0.31 / 0.30 \\
LFM2 1.2B            & 0.79 & 0.19 / 0.31 & 0.20 / 0.30 & 0.13 & 0.15 & 0.10 & 0.08 & 0.32 & 0.25 / 0.23 \\
LLaMA-3 1B           & 0.76 & 0.18 / 0.31 & 0.18 / 0.29 & 0.13 & 0.16 & 0.10 & 0.10 & 0.37 & 0.27 / 0.25 \\
LLaMA-3 3B           & 0.72 & 0.17 / 0.28 & 0.16 / 0.25 & 0.12 & 0.14 & 0.10 & 0.08 & 0.29 & 0.24 / 0.20 \\
LLaMA-3 8B           & 0.64 & 0.16 / 0.26 & 0.15 / 0.23 & 0.11 & 0.13 & 0.09 & 0.08 & 0.25 & 0.20 / 0.18 \\
RadPhi-2               & 0.71 & 0.18 / 0.28 & 0.17 / 0.25 & 0.12 & 0.15 & 0.10 & 0.08 & 0.27 & 0.24 / 0.21 \\
MediPhi               & 0.66 & 0.17 / 0.28 & 0.16 / 0.23 & 0.11 & 0.14 & 0.09 & 0.08 & 0.25 & 0.22 / 0.19 \\
RadLLaMA 7B          & 0.69 & 0.17 / 0.28 & 0.16 / 0.25 & 0.11 & 0.13 & 0.09 & 0.08 & 0.28 & 0.25 / 0.22 \\
Qwen-3 1.7B          & 0.67 & 0.17 / 0.28 & 0.17 / 0.24 & 0.12 & 0.13 & 0.10 & 0.08 & 0.25 & 0.22 / 0.19 \\
Qwen-3 4B            & 0.66 & 0.16 / 0.27 & 0.15 / 0.23 & 0.11 & 0.13 & 0.09 & 0.08 & 0.24 & 0.21 / 0.18 \\
Qwen-3 8B            & 0.64 & 0.17 / 0.26 & 0.15 / 0.23 & 0.11 & 0.13 & 0.09 & 0.08 & 0.23 & 0.20 / 0.18 \\
SmolLM 360M          & 1.21 & 0.28 / 0.50 & 0.31 / 0.53 & 0.20 & 0.20 & 0.12 & 0.09 & 0.61 & 0.49 / 0.45 \\
SmolLM 1.7B          & 0.84 & 0.21 / 0.35 & 0.22 / 0.32 & 0.15 & 0.17 & 0.11 & 0.09 & 0.34 & 0.29 / 0.25 \\
SmolLM 3B            & 0.68 & 0.17 / 0.27 & 0.16 / 0.24 & 0.11 & 0.13 & 0.10 & 0.08 & 0.25 & 0.21 / 0.18 \\

%% file: tables/supp_table3_explanation_similarity.tex
Gemma-3 270M & \pmsd{0.80}{0.09} & \pmsd{0.68}{0.16} & \pmsd{0.54}{0.19} \\
Gemma-3 1B   & \pmsd{0.83}{0.09} & \pmsd{0.73}{0.16} & \pmsd{0.59}{0.20} \\
Gemma-3 4B   & \pmsd{0.84}{0.08} & \pmsd{0.76}{0.15} & \pmsd{0.63}{0.20} \\
MedGemma 4B  & \pmsd{0.84}{0.09} & \pmsd{0.75}{0.16} & \pmsd{0.61}{0.20} \\
LFM2 350M    & \pmsd{0.81}{0.09} & \pmsd{0.70}{0.16} & \pmsd{0.56}{0.19} \\
LFM2 1.2B    & \pmsd{0.83}{0.09} & \pmsd{0.73}{0.16} & \pmsd{0.60}{0.20} \\
LLaMA-3 1B   & \pmsd{0.82}{0.09} & \pmsd{0.71}{0.16} & \pmsd{0.57}{0.20} \\
LLaMA-3 3B   & \pmsd{0.83}{0.09} & \pmsd{0.74}{0.16} & \pmsd{0.61}{0.20} \\
LLaMA-3 8B   & \pmsd{0.84}{0.09} & \pmsd{0.76}{0.16} & \pmsd{0.63}{0.20} \\
RadPhi-2       & \pmsd{0.84}{0.08} & \pmsd{0.75}{0.15} & \pmsd{0.61}{0.20} \\
MediPhi       & \pmsd{0.84}{0.09} & \pmsd{0.75}{0.16} & \pmsd{0.62}{0.20} \\
RadLLaMA 7B  & \pmsd{0.84}{0.09} & \pmsd{0.75}{0.16} & \pmsd{0.62}{0.20} \\
Qwen-3 1.7B  & \pmsd{0.84}{0.08} & \pmsd{0.75}{0.15} & \pmsd{0.62}{0.20} \\
Qwen-3 4B    & \pmsd{0.85}{0.09} & \pmsd{0.76}{0.15} & \pmsd{0.63}{0.20} \\
Qwen-3 8B    & \pmsd{0.85}{0.08} & \pmsd{0.76}{0.15} & \pmsd{0.63}{0.20} \\
SmolLM 360M  & \pmsd{0.78}{0.10} & \pmsd{0.64}{0.16} & \pmsd{0.50}{0.19} \\
SmolLM 1.7B  & \pmsd{0.82}{0.09} & \pmsd{0.71}{0.16} & \pmsd{0.57}{0.20} \\
SmolLM 3B    & \pmsd{0.84}{0.09} & \pmsd{0.75}{0.15} & \pmsd{0.62}{0.20} \\

%% file: tables/supp_table4_computing_cost.tex
GREEN & 6.74B & -- & -- & -- & 6.10 & 22.1 \\
\midrule
Qwen-3 1.7B & 1.72B & 26.1 & 14.2 & 5.4 & 6.61 & 24.0 \\
Qwen-3 4B & 4.02B & 55.2 & 28.6 & 10.9 & 8.51 & 30.8 \\
Qwen-3 8B & 8.19B & 83.6 & 43.3 & 16.5 & 8.80 & 31.9 \\
\midrule
LLaMA-3 1B & 1.24B & 14.9 & 8.1 & 3.1 & 3.02 & 10.9 \\
LLaMA-3 3B & 3.21B & 35.3 & 19.4 & 7.4 & 5.28 & 19.1 \\
LLaMA-3 8B & 8.03B & 73.0 & 38.1 & 14.5 & 6.09 & 22.1 \\
RadLLaMA 7B & 6.74B & 70.1 & 36.4 & 13.9 & 7.28 & 26.4 \\
\midrule
Gemma-3 270M & 0.27B & 17.5 & 7.5 & 2.8 & 2.39 & 8.7 \\
Gemma-3 1B & 1.00B & 27.1 & 13.7 & 5.2 & 3.01 & 10.9 \\
Gemma-3 4B & 4.30B & 58.8 & 29.6 & 11.3 & 4.97 & 18.0 \\
MedGemma 4B$^\dagger$ & 4.30B & 64.5 & 32.2 & 12.3 & 11.04 & 40.0 \\
\midrule
SmolLM 360M & 0.36B & 9.2 & 5.0 & 1.9 & 6.75 & 24.5 \\
SmolLM 1.7B & 1.71B & 21.2 & 11.6 & 4.4 & 4.88 & 17.7 \\
SmolLM 3B & 3.08B & 34.7 & 19.0 & 7.2 & 6.25 & 22.7 \\
\midrule
LFM2 350M & 0.35B & 6.9 & 3.7 & 1.4 & 3.41 & 12.4 \\
LFM2 1.2B & 1.17B & 14.8 & 8.0 & 3.1 & 3.29 & 11.9 \\
\midrule
MediPhi & 3.82B & 48.9 & 25.3 & 9.6 & 7.06 & 25.6 \\
RadPhi-2 & 2.78B & 37.0 & 20.5 & 7.8 & 5.62 & 20.4 \\
\midrule
Total (18 models) &  & 698.8 & 364.2 & 138.8 &  &  \\

%% file: tables/supp_table5_cleaning.tex
Original report pairs & 80,004 & 10,001 & 10,001 \\
\midrule
\multicolumn{4}{@{}l}{\textit{Cleaning steps (in order)}} \\
Benchmark/calibration overlap & 3,616 & 447 & 456 \\
Labels under zero counts (edited) & (673) & (82) & (80) \\
Non-standard category headers & 1,282 & 150 & 158 \\
Failed labelling & 9 & 0 & 0 \\
Count--list mismatch & 5,604 & 664 & 706 \\
Label/format inconsistency & 367 & 55 & 40 \\
\midrule
Report pairs after cleaning & 69,126 & 8,685 & 8,641 \\

%% file: tables/supp_table5_training_data.tex
\multicolumn{4}{@{}l}{\textit{Clinically significant errors per pair}} \\
Total                      & 3.25 & 3.20 & 3.20 \\
(a) False finding          & 1.13 & 1.11 & 1.12 \\
\quad normal               & 0.20 & 0.20 & 0.21 \\
\quad abnormal             & 0.93 & 0.91 & 0.91 \\
(b) Missing finding        & 1.54 & 1.51 & 1.51 \\
\quad normal               & 0.27 & 0.27 & 0.26 \\
\quad abnormal             & 1.27 & 1.24 & 1.25 \\
(c) Location               & 0.19 & 0.19 & 0.19 \\
(d) Severity               & 0.19 & 0.19 & 0.19 \\
(e) False comparison       & 0.11 & 0.12 & 0.11 \\
(f) Omitted comparison     & 0.08 & 0.08 & 0.08 \\
Error-free pairs (\%)      & 10.8 & 11.1 & 11.6 \\
\midrule
\multicolumn{4}{@{}l}{\textit{Matched findings per pair}} \\
Total                      & 2.01 & 2.00 & 2.01 \\
\quad normal               & 1.03 & 1.03 & 1.01 \\
\quad abnormal             & 0.99 & 0.98 & 1.00 \\

%% file: tables/supp_table6_base_models.tex
Qwen-3  & Qwen3-1.7B             & 1.7B & General   & \texttt{Qwen/Qwen3-1.7B} & 2 & 16 & 64 \\
        & Qwen3-4B               & 4B   & General   & \texttt{Qwen/Qwen3-4B} & 4 & 8 & 64 \\
        & Qwen3-8B               & 8B   & General   & \texttt{Qwen/Qwen3-8B} & 4 & 8 & 64 \\
\midrule
LLaMA   & Llama-3.2-1B-Instruct  & 1B   & General   & \texttt{meta-llama/Llama-3.2-1B-Instruct} & 2 & 16 & 64 \\
        & Llama-3.2-3B-Instruct  & 3B   & General   & \texttt{meta-llama/Llama-3.2-3B-Instruct} & 2 & 16 & 64 \\
        & Llama-3.1-8B-Instruct  & 8B   & General   & \texttt{meta-llama/Llama-3.1-8B-Instruct} & 4 & 8 & 64 \\
        & RadLLaMA-7b            & 7B   & Radiology & \texttt{StanfordAIMI/RadLLaMA-7b} & 4 & 16 & 32 \\
\midrule
Gemma-3 & Gemma-3-270M-it        & 270M & General   & \texttt{google/gemma-3-270m-it} & 2 & 8 & 128 \\
        & Gemma-3-1B-it          & 1B   & General   & \texttt{google/gemma-3-1b-it} & 2 & 8 & 128 \\
        & Gemma-3-4B-it          & 4B   & General   & \texttt{google/gemma-3-4b-it} & 4 & 8 & 64 \\
        & MedGemma-4B-it         & 4B   & Medical   & \texttt{google/medgemma-4b-it} & 4 & 4 & 128 \\
\midrule
SmolLM  & SmolLM2-360M-Instruct  & 360M & General   & \texttt{HuggingFaceTB/SmolLM2-360M-Instruct} & 2 & 16 & 64 \\
        & SmolLM2-1.7B-Instruct  & 1.7B & General   & \texttt{HuggingFaceTB/SmolLM2-1.7B-Instruct} & 2 & 32 & 32 \\
        & SmolLM3-3B             & 3B   & General   & \texttt{HuggingFaceTB/SmolLM3-3B} & 2 & 16 & 64 \\
\midrule
LFM2    & LFM2-350M              & 350M & General   & \texttt{LiquidAI/LFM2-350M} & 2 & 32 & 32 \\
        & LFM2-1.2B              & 1.2B & General   & \texttt{LiquidAI/LFM2-1.2B} & 2 & 32 & 32 \\
\midrule
Phi     & MediPhi-Instruct       & 3.8B & Medical   & \texttt{microsoft/MediPhi-Instruct} & 4 & 16 & 32 \\
        & RadPhi-2               & 2.7B & Radiology & \texttt{StanfordAIMI/RadPhi-2} & 2 & 16 & 64 \\